\documentclass[11pt,twoside,leqno,onecolumn]{article}

\usepackage[letterpaper]{geometry}

\usepackage{siamproceedings}

\usepackage[table]{xcolor}
\usepackage[T1]{fontenc}
\usepackage{amsfonts}
\usepackage{graphicx}
\usepackage{epstopdf}
\usepackage{enumitem}
\usepackage{algorithmic}
\ifpdf

  \DeclareGraphicsExtensions{.eps,.pdf,.png,.jpg}
\else
  \DeclareGraphicsExtensions{.eps}
\fi

\newsiamremark{remark}{Remark}
\newsiamremark{hypothesis}{Hypothesis}
\crefname{hypothesis}{Hypothesis}{Hypotheses}
\newsiamthm{claim}{Claim}

\usepackage{amsopn}

\DeclareMathOperator*{\argmin}{arg\,min}

\DeclareMathOperator*{\argmax}{arg\,max}

\usepackage{booktabs}

\usepackage{multirow}

\begin{document}

\title{\LARGE Calibration Without a Calibration Set: Analytic Leave-One-Out Temperature Scaling for Ridge Classifiers}
\author{Farhad Pourkamali-Anaraki\\Department of Mathematical and Statistical Sciences, University of Colorado Denver\\
Email: \email{farhad.pourkamali@ucdenver.edu} \and Nisar R.~Ahmed\\Aerospace Engineering Sciences, University of Colorado Boulder\\ Email: \email{nisar.ahmed@colorado.edu}}


\date{}

\maketitle

\fancyfoot[C]{\thepage}



\begin{abstract} 
Ridge classifiers provide an analytic approach to adapting pretrained models to downstream classification tasks by learning a linear prediction head through regularized least squares on frozen feature representations. However, applying softmax directly to their class scores can produce substantially underconfident predictions, even when classification accuracy is high. To address this problem, we propose an analytic calibration framework that requires no separate calibration set. The framework recovers exact leave-one-out predictions from a single ridge fit by analytically removing each training sample's influence on its own fitted scores. These predictions are used to jointly select the regularization strength and a positive score scale, equivalent to inverse temperature, by minimizing the leave-one-out negative log-likelihood. The computational formulation relies on Cholesky factorization and triangular solves, avoiding both the construction of the full hat matrix and repeated classifier fitting. Experiments on two remote sensing imagery datasets, AIDERv2 and EuroSAT, across four pretrained backbones demonstrate substantial improvements in probabilistic prediction quality, with calibration performance generally comparable to held-out temperature scaling. We further examine the statistical and computational advantages of the proposed framework through comparisons with in-sample scaling, cross-validation-based calibration, and gradient-based linear probing. Among the studied backbones, MobileNet-V2 offers a particularly efficient configuration, with feature extraction taking tens of seconds and ridge fitting and calibration requiring less than a second on both benchmarks at a fixed regularization strength. Overall, the proposed framework provides a practical approach to efficient and calibrated model adaptation in resource-constrained environments, with broad applicability to remote sensing tasks.\end{abstract}

\section{Introduction}
Pretraining has become a central paradigm in modern machine learning \cite{he2023foundation,awais2025foundation,he2024foundation,chen2024understanding,kazmierczak2025explainability}. The basic idea is to train a deep learning model on a large and diverse source dataset so that it learns broadly useful feature representations, and then adapt those representations to a specific downstream task, thereby reducing the need to train each model from scratch. This paradigm has been particularly influential in computer vision, where massive labeled datasets such as ImageNet-1K \cite{russakovsky2015imagenet} and Kinetics \cite{kay2017kinetics} have supported the development of pretrained convolutional neural networks and vision transformers \cite{GU2018354,dosovitskiy2021an,rodrigo2024comprehensive}. Today, many of these models are readily available as open-weight models, allowing researchers and practitioners to directly reuse and adapt their learned representations.

For image classification tasks, a pretrained model consists of an encoder, referred to as the backbone, that maps each input image to a feature representation, followed by a task-specific prediction head whose output dimension matches the number of target classes \cite{kornblith2019better,goldblum2023battle}. This modular structure allows downstream adaptation to update only the prediction head, selected components of the backbone, or the entire model. In linear probing, the pretrained backbone remains fixed, and only a newly introduced linear classification head is trained on the downstream dataset \cite{tomihari2024understanding}. In contrast, full fine-tuning updates both the backbone and the prediction head, allowing the feature representations themselves to adapt to the target task \cite{kumar2022finetuning}. These strategies represent common approaches to downstream adaptation, differing in both computational cost and the extent to which pretrained representations are modified \cite{marks2025closer}.

These adaptation techniques, along with the broader family of parameter-efficient fine-tuning methods, typically rely on gradient-based optimization via automatic differentiation \cite{ni2024pace}. Trainable parameters are updated by minimizing the cross-entropy loss with gradient descent \cite{10376886}, requiring repeated forward passes to evaluate the loss followed by backward passes to compute gradients with respect to the trainable parameters. For large models, these steps can be computationally prohibitive, particularly in resource-constrained environments where memory and compute budgets are limited. Beyond cost, gradient-based adaptation also introduces sensitive hyperparameter choices, including the optimizer, learning rate, and number of update steps. Therefore, the quality of the adapted model can vary substantially across configurations \cite{Li2020Rethinking,sivaprasad2020optimizer}. 

These considerations motivate adaptation strategies that eliminate the need for iterative gradient computations and parameter updates. One such strategy is closely related to linear probing but obtains the prediction head analytically. In this setting, the pretrained backbone is kept fixed, and the downstream training samples are passed through it just once to extract their representations. These features are then used to fit a ridge regression model with one-hot encoded class labels as targets \cite{bertinetto2019meta,zhuang2022acil,mcdonnell2023ranpac,zhuang2024ds,NEURIPS2024_9713d53e,peng2025tsvd}. Despite the benefits of their analytic structure, existing ridge classifiers raise an important question about the reliability of their predicted probabilities.  A well-calibrated classifier assigns probabilities that agree with empirical outcome frequencies \cite{guo2017calibration,nunes2025beyond}. 

In this paper, we reveal that applying softmax directly to ridge classification scores can produce substantial underconfidence, even when classification accuracy is high. 
This behavior stems from a mismatch between the scale encouraged by the squared-error objective and the interpretation of the resulting scores as logits. Specifically, even a score vector that exactly matches the correct one-hot target yields a softmax probability of \(\exp(1)/(\exp(1)+K-1)\) for the correct class, where \(K\) is the number of classes. For \(K=4\), this probability is approximately \(0.4754\). Thus, accurate predictions with scores close to their one-hot targets can receive confidence values substantially below their observed accuracy. This mismatch motivates rescaling the ridge classifier's scores before applying softmax to obtain class probabilities. 

A widely used approach is temperature scaling, a post-hoc calibration method applicable to classifiers that produce logits or class scores \cite{balanya2024adaptive}. It divides these scores by  a single positive temperature parameter, which is selected by minimizing 
the cross-entropy loss on a separate labeled calibration set while  keeping the trained classifier fixed \cite{kobayashi2025temperature}. 
However, requiring a separate calibration set introduces two important limitations. First, 
reserving samples for calibration reduces the amount of labeled data available for fitting the classifier, which can adversely affect 
predictive performance, particularly when labeled data are scarce. Second, the estimated temperature and the resulting calibration performance can be sensitive to the particular partition of the 
available data. This sensitivity is especially relevant when the data  span diverse conditions, sources, or subgroups \cite{le2024confidence}.

The key contribution of this work is to exploit the analytic structure of ridge classifiers to eliminate the need for a separate calibration set. Specifically, we recover exact leave-one-out class scores from a single full-data fit and use them to estimate the temperature parameter by minimizing cross-entropy loss. Each leave-one-out score represents the prediction for a training sample from a classifier fitted without that sample, providing an out-of-sample basis for calibration. The computation relies on the ridge hat matrix \cite{golub1979generalized,van2021fast}, which maps the training labels to fitted class scores and describes how each sample's label contributes to those predictions. Its diagonal entries, known as ridge leverage scores, measure how strongly each sample influences its own fitted scores \cite{cohen2017input}. These leverage scores allow us to analytically remove that self-influence. We compute the required quantities efficiently using Cholesky factorization and triangular solves, without forming the full hat matrix or repeatedly refitting the classifier. 

\begin{figure}[htbp!]
    \centering
\includegraphics[width=0.95\linewidth]{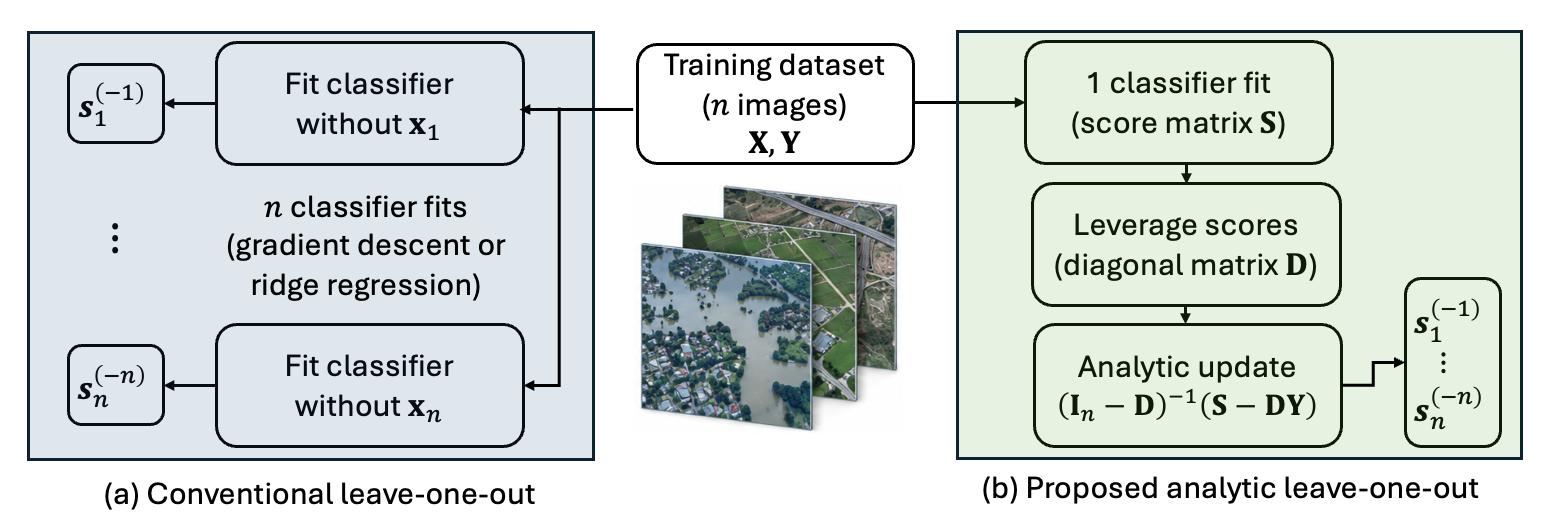}
    \caption{Comparison of (a) conventional and (b) analytic leave-one-out procedures. Conventional leave-one-out requires \(n\) separate classifier fits, one for each omitted sample. In contrast, the proposed framework obtains all leave-one-out scores from a single closed-form ridge fit.}
    \label{fig:overall}
\end{figure}

Figure~\ref{fig:overall} illustrates the difference between the proposed framework and conventional approaches to obtaining out-of-sample predictions for calibration. The proposed approach is particularly attractive for adapting pretrained models because feature extraction requires only a single forward pass through the backbone. Once these features are computed, both fitting the ridge classifier and recovering exact leave-one-out predictions involve only standard linear algebra operations. In contrast, gradient-based approaches require repeated model training across sample exclusions in leave-one-out or data partitions in cross-validation. For full fine-tuning, each training run entails multiple forward and backward passes through the entire backbone, making the computational burden particularly substantial for large pretrained 
models. 

The remainder of this paper is organized as follows. Section~\ref{sec:adaptation} introduces the notation used throughout the paper and goes over several adaptation strategies, including both gradient-based
and analytic techniques. Section~\ref{sec:calibration} develops the proposed calibration framework. We first examine the calibration properties of ridge classifiers and establish the connection between temperature scaling and target-matrix rescaling, followed by the proposed calibration approach. Section~\ref{sec:experiments} provides the experimental evaluation, including comparisons across pretrained architectures, calibration analyses, and comparisons with gradient-based adaptation strategies. Finally, Section~\ref{sec:conc} concludes the paper and discusses the implications of the proposed approach for adaptation in resource-constrained environments.

\section{Pretrained Model Adaptation}
\label{sec:adaptation}

A pretrained classification model can be viewed as the composition of two main components: a feature extractor, or backbone, that transforms the raw input into a feature representation capturing information useful for prediction, and a prediction head that maps this representation to class-specific scores. The backbone may correspond to a convolutional network, a vision transformer, or another architecture designed to extract informative representations.

Let $f_{\boldsymbol{\theta}}:\mathcal{Z}\rightarrow\mathbb{R}^{d}$ denote the backbone parameterized by $\boldsymbol{\theta}$, where $\mathcal{Z}$ denotes the input space and $d$ is the dimension of the resulting feature representation. Hence, for a  given input
$\mathbf{z}\in\mathcal{Z}$, the backbone produces an embedding in the form of $\mathbf{x}
=
f_{\boldsymbol{\theta}}(\mathbf{z})
\in\mathbb{R}^{d}$. If the pretraining task involves $K_{\mathrm{pre}}$ classes, the feature representation produced by the backbone is mapped to $K_{\mathrm{pre}}$ class scores through a linear prediction head parameterized by the weight matrix  $\mathbf{W}_{\mathrm{pre}}\in\mathbb{R}^{d\times K_{\mathrm{pre}}}$
and the bias vector $\mathbf{b}_{\mathrm{pre}}\in\mathbb{R}^{K_{\mathrm{pre}}}$:
\[
\mathbf{s}_{\mathrm{pre}}
=
\mathbf{W}_{\mathrm{pre}}^{\top}\mathbf{x}
+
\mathbf{b}_{\mathrm{pre}}
\in\mathbb{R}^{K_{\mathrm{pre}}}.
\]
We use the transpose of the weight matrix in the above formula to ensure that the
predicted scores or logits form a column vector.  Moreover, throughout this paper, we use boldface lowercase letters to denote vectors and boldface uppercase letters to denote matrices. 

The corresponding class probabilities are then obtained by applying
the softmax function \cite{tao2023dual}:
\[
p_k
=
\frac{\exp(s_{\mathrm{pre},k})}
{\sum_{j=1}^{K_{\mathrm{pre}}}\exp(s_{\mathrm{pre},j})},
\qquad
k=1,\ldots,K_{\mathrm{pre}},
\]
where $s_{\mathrm{pre},k}$ denotes the $k$-th element of  $\mathbf{s}_{\mathrm{pre}}$. We often interpret each class probability as the model's estimate of how likely the given input is to belong to that class. 
Also, for a given input with class label $y\in\{1,\ldots,K_{\mathrm{pre}}\}$, the cross-entropy loss, also known as log loss or negative log-likelihood, is defined in terms of the predicted probability assigned to the true class:
\[
\ell_{\mathrm{CE}}=-\log p_y.
\]

During pretraining, the backbone parameters $\boldsymbol{\theta}$ and the prediction-head parameters $\mathbf{W}_{\mathrm{pre}}$ and $\mathbf{b}_{\mathrm{pre}}$ are jointly learned by minimizing the average cross-entropy loss over the pretraining data, such as the ImageNet-1K dataset with $K_{\mathrm{pre}}=1,\!000$ classes. Although pretraining often incurs a substantial upfront computational cost, the resulting model architecture and learned parameters can be made available for reuse and adaptation to downstream tasks. This paper focuses on downstream adaptation, with the goal of improving its computational efficiency and the reliability of the resulting predictions. In the following, we review two distinct approaches to model adaptation: gradient-based and analytic methods.

\subsection{Gradient-Based Adaptation}
\label{sec:gradient_adaptation}
Consider now a downstream classification problem with $K$ classes and a
task-specific training dataset $\mathcal{D}=\{(\mathbf{z}_i,y_i)\}_{i=1}^{n}$,
where $\mathbf{z}_i\in\mathcal{Z}$ denotes the $i$-th input or image and
$y_i\in\{1,\ldots,K\}$ represents its label. In general, $K$ differs
from $K_{\mathrm{pre}}$ and is often substantially smaller, as pretrained
models are commonly adapted from large-scale classification tasks to more
specialized downstream problems. Thus, the minimum change required during adaptation is to replace the original pretraining head with a new task-specific head parameterized by
$\mathbf{W}\in\mathbb{R}^{d\times K}$ and
$\mathbf{b}\in\mathbb{R}^{K}$.

 To this end, gradient-based adaptation minimizes the average cross-entropy
loss over the downstream training data $\mathcal{D}$. This optimization is performed iteratively through forward and backward
passes. In each forward pass, the current model parameters are used to
compute the feature representations and
the loss function value. The backward pass then uses automatic
differentiation to compute the gradients of the loss with respect to the
trainable parameters, which are subsequently updated by gradient descent. 

Different gradient-based adaptation strategies
primarily differ in which parameters are treated as trainable during this
process.  In linear probing (LP), the pretrained backbone is kept fixed and only the
new task-specific prediction head is learned. Thus, the pretrained backbone
parameters $\boldsymbol{\theta}$ remain unchanged, while $\mathbf{W}$ and
$\mathbf{b}$ are optimized by minimizing the average cross-entropy loss.

In full fine-tuning (FT), both the pretrained backbone and the newly
introduced prediction head are updated. The average cross-entropy loss is
therefore minimized jointly with respect to $\boldsymbol{\theta}$,
$\mathbf{W}$, and $\mathbf{b}$. This additional flexibility allows the
feature representation itself to adapt to the downstream data, but requires
backpropagation through the entire network and consequently introduces
greater computational and memory requirements than approaches that keep the
backbone fixed.

Beyond training only the prediction head through LP or updating all model parameters through FT, parameter-efficient fine-tuning (PEFT)  methods provide additional ways to adapt a pretrained model \cite{han2024parameter}. 
These methods introduce trainable components within the backbone while keeping the pretrained weights fixed. For example, adapter-based methods insert small trainable modules into selected layers, often using a bottleneck structure that projects intermediate features into a lower-dimensional space, applies a nonlinear transformation, and projects them back to the original dimension. Low-rank adaptation (LoRA) instead represents updates to selected weight matrices as products of two smaller trainable matrices, allowing the model to modify its internal transformations using relatively few parameters \cite{hu2022lora}. 

Although these approaches reduce the number of trainable parameters relative to FT, they still rely on iterative gradient-based optimization. This iterative process can pose computational challenges, particularly when convergence is slow; for example, LoRA has been shown to converge substantially more slowly than FT in certain settings \cite{wang2024lora}. Moreover, the resulting predictor can depend on parameter initialization, mini-batch ordering, learning rate, and the number of training epochs, making both predictive performance and computational cost difficult to anticipate. These dependencies have motivated studies of training dynamics and techniques for improving the solutions obtained through gradient-based optimization. For example, Danovski et al.~\cite{danovski2024dynamical} examine how initialization and learning rate influence the stability of neural network training trajectories, identifying distinct dynamical regimes in a shallow classification network. Methods such as stochastic weight averaging~\cite{izmailov2018averaging} exploit these trajectories by averaging weights across training iterations to improve generalization. Although such techniques can improve gradient-based training, they retain the underlying iterative optimization process. 


\subsection{Analytic Adaptation Using Ridge Classifier}
\label{sec:ridge}
We now consider an alternative to the gradient-based adaptation strategies described above. Specifically, we keep the pretrained backbone fixed and fit the task-specific head using ridge regression. This leads to an analytic adaptation procedure that requires only  one forward pass through the pretrained backbone followed by regularized least squares.

To formalize this approach, recall the downstream training dataset $\mathcal{D}=\{(\mathbf{z}_i,y_i)\}_{i=1}^{n}$. We first pass each input through the pretrained backbone
$f_{\boldsymbol{\theta}}$ to obtain its $d$-dimensional feature representation, i.e., $\mathbf{x}_i = f_{\boldsymbol{\theta}}(\mathbf{z}_i)
\in \mathbb{R}^{d},
i=1,\ldots,n$.
The backbone parameters $\boldsymbol{\theta}$ remain fixed throughout this
process. Stacking the resulting feature vectors as rows gives the feature
matrix:
\[
\mathbf{X}
=
\begin{bmatrix}
\mathbf{x}_1^\top\\
\vdots\\
\mathbf{x}_n^\top
\end{bmatrix}
\in \mathbb{R}^{n\times d}.
\]
Similarly, each class label $y_i$ in the training set $\mathcal{D}$ is represented by a one-hot vector
$\mathbf{y}_i\in\mathbb{R}^{K}$. Stacking these vectors as rows gives the target matrix:
\[
\mathbf{Y}
=
\begin{bmatrix}
\mathbf{y}_1^\top\\
\vdots\\
\mathbf{y}_n^\top
\end{bmatrix}
\in \mathbb{R}^{n\times K}.
\]

Given the feature matrix $\mathbf{X}$ and target matrix $\mathbf{Y}$,
we fit a multiclass ridge classifier by solving the regularized
least-squares problem:
\begin{equation}
\widehat{\mathbf{W}}_{\lambda}
=
\argmin_{\mathbf{W}\in\mathbb{R}^{d\times K}}
\left\|
\mathbf{Y}-\mathbf{X}\mathbf{W}
\right\|_F^2
+
\lambda\|\mathbf{W}\|_F^2,\label{eq:lst}
\end{equation}
where $\lambda>0$ is the ridge regularization parameter and
$\|\cdot\|_F$ denotes the matrix Frobenius norm. 
The penalty \(\lambda\|\mathbf{W}\|_{F}^{2}\) discourages large classifier weights, helping control overfitting and improving numerical stability, particularly when the extracted features are highly correlated.

The minimizer of the above optimization problem
has the following closed-form expression:
\begin{equation}
\widehat{\mathbf{W}}_{\lambda}
=
\left(
\mathbf{X}^{\top}\mathbf{X}
+
\lambda\mathbf{I}_d
\right)^{-1}
\mathbf{X}^{\top}\mathbf{Y}. \label{eq:closed-solution}
\end{equation}
Here, $\mathbf{G}=\mathbf{X}^{\top}\mathbf{X}\in\mathbb{R}^{d\times d}$
is the feature Gram matrix, whose entries are dot products
between columns of $\mathbf{X}$. 
In practice, we compute the solution without explicitly forming
a matrix inverse. Since $\mathbf{G}$ is symmetric positive
semidefinite and $\lambda>0$, the matrix
$\mathbf{A}_{\lambda}=\mathbf{G}+\lambda\mathbf{I}_d$
is positive definite and admits a Cholesky factorization in the form of \cite{higham2009cholesky}:
\[
\mathbf{A}_{\lambda}
=
\mathbf{L}_{\lambda}\mathbf{L}_{\lambda}^{\top},
\]
where $\mathbf{L}_{\lambda}$ is lower triangular with positive
diagonal entries. The classifier weights in Equation \eqref{eq:closed-solution} are then obtained by
solving the two triangular systems:
\begin{equation}
\mathbf{L}_{\lambda}\mathbf{Q}=\mathbf{X}^{\top}\mathbf{Y},
\qquad
\mathbf{L}_{\lambda}^{\top}\widehat{\mathbf{W}}_{\lambda}
=
\mathbf{Q},
\end{equation}
where $\mathbf{Q}\in\mathbb{R}^{d\times K}$ is an intermediate
matrix. Hence, for fixed $\mathbf{X}$, $\mathbf{Y}$, and $\lambda>0$, the resulting
prediction head is uniquely determined and does not depend on
random initialization or an iterative optimization trajectory. Nevertheless, the choice of $\lambda$ affects the resulting
classifier. Although data-driven regularization selection is
well established in ridge regression, its role in jointly
improving classification and probability calibration within
analytic pretrained-model adaptation remains underexplored.



Despite these advantages, two important questions remain when adapting pretrained models using the discussed approach: 
(1) how to select the regularization parameter in a data-driven
manner, and (2) how to obtain calibrated class probabilities from
the resulting scores. 

\section{Calibration of Analytic Ridge Classifiers}
\label{sec:calibration}

The analytic ridge classifier introduced in Section~\ref{sec:ridge} produces a vector of class scores for each input. Although their relative ordering determines the predicted class, these scores do not directly represent class probabilities. Applying softmax produces a valid probability vector, but does not guarantee calibrated predictions. In particular, the ridge head fits one-hot targets using the regularized least-squares objective presented in Equation \eqref{eq:lst}; the scale of its scores is not chosen to minimize the negative log-likelihood of the resulting softmax probabilities.

To illustrate this mismatch, recall the example from the introduction. Suppose that, on a collection of labeled examples, the classifier exactly reproduces the one-hot targets. For each example, the correct class receives a score of one, while the remaining $K-1$ classes receive scores of zero. The predicted class is therefore correct, but its softmax confidence is only $\exp(1)/(\exp(1)+K-1)$. For $K>1$, this confidence is strictly less than one and decreases with the number of classes. Thus, on this collection, the classifier is underconfident: its confidence falls below its empirical accuracy of one. This example demonstrates that fitting one-hot targets does not, by itself, produce an appropriate scale for softmax probabilities. It motivates revisiting the use of unscaled one-hot targets in prior work, as their fixed scale need not be optimal for probabilistic prediction. 

Therefore, in this section, we relate target scaling to temperature scaling, derive an efficient leave-one-out calibration procedure, and extend this procedure to data-driven regularization.

\subsection{Assessing Predictive Calibration}
\label{sec:calibration_metrics}

We consider confidence calibration, which requires the probability of a
correct prediction to agree with the confidence assigned to that prediction \cite{krause2025probabilistic}.
For evaluation sample $i$, let $p_{ik}$ denote the predicted probability of
class $k$, and define:
\[
\widehat{y}_i=\argmax_{k\in\{1,\ldots,K\}}p_{ik},
\qquad
q_i=p_{i,\widehat{y}_i}.
\]
At the population level, confidence calibration means that
$\Pr(\widehat{y}=y\mid q)=q$ \cite{qian2025extending}. 
Reliability diagrams assess this agreement empirically. Given
$n_{\mathrm{test}}$ evaluation samples, partition $[0,1]$ into $M$
disjoint confidence bins $I_1,\ldots,I_M$ and define
$
B_m=\{i:q_i\in I_m\}$.
For each nonempty bin, the empirical accuracy and average confidence are:
\begin{equation}
\operatorname{acc}(B_m)
=\frac{1}{|B_m|}\sum_{i\in B_m}\mathbb{I}\{\widehat{y}_i=y_i\}, \nonumber
\label{eq:bin_accuracy}
\end{equation}
and
\begin{equation}
\operatorname{conf}(B_m)
=\frac{1}{|B_m|}\sum_{i\in B_m}q_i, \nonumber 
\label{eq:bin_confidence}
\end{equation}
where $\mathbb{I}\{\cdot\}$ denotes the indicator function.
A reliability diagram plots $\operatorname{acc}(B_m)$ against
$\operatorname{conf}(B_m)$. Points near the diagonal indicate agreement
between empirical accuracy and confidence; points below or above it indicate
overconfidence or underconfidence, respectively. 

The empirical expected calibration error (ECE) summarizes this discrepancy:
\[
\operatorname{ECE}
=\sum_{m:|B_m|>0}\frac{|B_m|}{n_{\mathrm{test}}}
\left|\operatorname{acc}(B_m)-\operatorname{conf}(B_m)\right|.
\]
Smaller ECE values indicate closer agreement under the chosen binning scheme.

\subsection{Target Scaling and Temperature Scaling}
\label{sec:target_scaling}

The linear dependence of the ridge solution on the target matrix provides
a direct way to control the scale of its class scores. For a fixed
$\lambda>0$, replace the one-hot target matrix $\mathbf{Y}$ with
$\mathbf{Y}_c=c\mathbf{Y}$, where $c>0$. The resulting prediction head is:
\begin{align}
\widehat{\mathbf{W}}_{\lambda,c}
&=(\mathbf{X}^{\top}\mathbf{X}+\lambda\mathbf{I}_d)^{-1}
\mathbf{X}^{\top}(c\mathbf{Y})\nonumber\\
&=c\widehat{\mathbf{W}}_{\lambda}.
\label{eq:target_scaled_head}
\end{align}
For any feature vector $\mathbf{x}$, define the unscaled score vector by
$\mathbf{s}(\mathbf{x};\lambda)
=\widehat{\mathbf{W}}_{\lambda}^{\top}\mathbf{x}$.
The scaled score vector is then:
\begin{equation}
\mathbf{s}(\mathbf{x};\lambda,c)
=\widehat{\mathbf{W}}_{\lambda,c}^{\top}\mathbf{x}
=c\widehat{\mathbf{W}}_{\lambda}^{\top}\mathbf{x}
=c\;\mathbf{s}(\mathbf{x};\lambda).
\end{equation}
For observation $i$, we write
$\mathbf{s}_i(\lambda)=\mathbf{s}(\mathbf{x}_i;\lambda)$ and
$\mathbf{s}_i(\lambda,c)=\mathbf{s}(\mathbf{x}_i;\lambda,c)
=c\,\mathbf{s}_i(\lambda)$.
In this notation, $i$ identifies the observation and an additional subscript
$k$ identifies the class when needed; $\lambda$ and $c$ appear in parentheses. 

\begin{figure}[htbp!]
    \centering
    \includegraphics[width=0.5\linewidth]{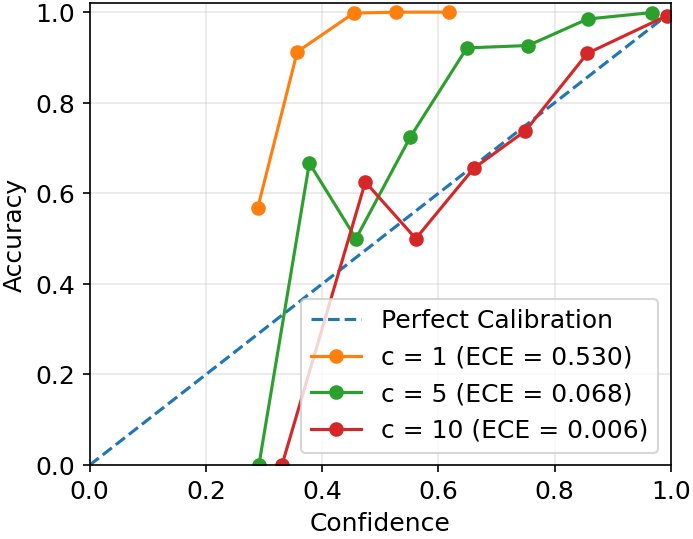}
    \caption{Effect of target scaling on ridge classifier calibration using ViT-B/16 features on AIDERv2. Scaling changes predictive confidence while classification accuracy remains fixed at $0.9661$.}
    \label{fig:ece_vs_c}
\end{figure}

Thus, scaling the targets when forming the matrix $\mathbf{Y}$ is exactly equivalent to scaling the class scores. Because $c>0$, this transformation preserves their ordering and hence the predicted class. Classification accuracy therefore remains unchanged for a fixed $\lambda$. In contrast, the softmax probabilities depend on $c$. Figure~\ref{fig:ece_vs_c} illustrates this effect for a ridge classifier trained on features extracted from AIDERv2 using the ViT-B/16 backbone. With $\lambda=100$ fixed, we consider three values of the scaling parameter: $c\in\{1,5,10\}$. The agreement between confidence and empirical accuracy varies considerably. The conventional choice $c=1$ produces substantial underconfidence, with a maximum confidence of approximately $0.6$. In this example, $c=10$ yields much closer agreement between confidence and empirical accuracy, reducing ECE by nearly two orders of magnitude relative to $c=1$.

This target-scaling perspective is equivalent to temperature
scaling~\cite{guo2017calibration}, which transforms raw scores according to:
\[
\mathbf{p}_T(\mathbf{x};\lambda)=\operatorname{softmax}(\mathbf{s}(\mathbf{x};\lambda)/T),
\qquad T>0.
\]
Setting the scalar $c=\frac{1}{T}$ gives
$\mathbf{p}_T(\mathbf{x};\lambda)=\operatorname{softmax}(c\;\mathbf{s}(\mathbf{x};\lambda))=\operatorname{softmax}(\mathbf{s}(\mathbf{x};\lambda,c))$.
Thus, target scaling is equivalent to selecting an inverse
temperature. 
Standard temperature scaling estimates this scalar by minimizing the negative log-likelihood (equivalently, the cross-entropy loss) on a labeled calibration set held out from the data used to fit the classifier. Reserving such a set reduces the number of
observations available to fit the prediction head, which can be undesirable
when downstream labels are scarce. Conversely, estimating the scale from
ordinary fitted training scores can be optimistic because each label has
already contributed to the fitted classifier. We instead exploit the
analytic ridge structure to find leave-one-out scores for
training observations without fitting a separate classifier for each one.

\subsection{Analytic Leave-One-Out Scores}
\label{sec:loo_scores}
For a fixed $\lambda>0$, define the ridge hat matrix:
\[
\mathbf{H}_{\lambda}
=
\mathbf{X}\mathbf{A}_{\lambda}^{-1}\mathbf{X}^{\top}
\in\mathbb{R}^{n\times n}.
\]
Here, $\mathbf{H}_{\lambda}$  maps the one-hot target matrix $\mathbf{Y}$ to the fitted score matrix $\mathbf{S}_{\lambda}$ because:
\[
\mathbf{S}_{\lambda}
=
\mathbf{X}\widehat{\mathbf{W}}_{\lambda}=\mathbf{X}\mathbf{A}_{\lambda}^{-1}\mathbf{X}^{\top}\mathbf{Y}
=
\mathbf{H}_{\lambda}\mathbf{Y}.
\]
In this setting, $\mathbf{s}_i(\lambda)$
denotes the fitted score vector for observation $i$, which is the transpose of the $i$-th row of $\mathbf{S}_{\lambda}$, and define
its ridge leverage score for $i=1,\ldots,n$:
\[
h_i(\lambda)
=
(\mathbf{H}_{\lambda})_{ii}
=
\mathbf{x}_i^{\top}\mathbf{A}_{\lambda}^{-1}\mathbf{x}_i\in\mathbb{R}.
\]
We now derive the score vector obtained by excluding observation
$i$ when fitting the prediction head and then evaluating the
resulting classifier at $\mathbf{x}_i$. Throughout this derivation,
the backbone and feature representations remain fixed, and the
same regularization parameter $\lambda$ is used.

The full-data ridge solution satisfies the normal equations:
\begin{equation}
\mathbf{A}_{\lambda}\widehat{\mathbf{W}}_{\lambda}
=
\mathbf{X}^{\top}\mathbf{Y}.\label{eq:full}
\end{equation}
Since these matrices can be expressed as sums of individual sample contributions:
\[
\mathbf{X}^{\top}\mathbf{X}
=
\sum_{j=1}^{n}\mathbf{x}_j\mathbf{x}_j^{\top},
\qquad
\mathbf{X}^{\top}\mathbf{Y}
=
\sum_{j=1}^{n}\mathbf{x}_j\mathbf{y}_j^{\top},
\]
removing observation $i$ subtracts
$\mathbf{x}_i\mathbf{x}_i^{\top}$ from the feature Gram matrix
and $\mathbf{x}_i\mathbf{y}_i^{\top}$ from the feature-label
matrix. Consequently, the leave-one-out weight matrix
$\widehat{\mathbf{W}}_{\lambda}^{(-i)}$ satisfies:
\begin{equation}
\left(
\mathbf{A}_{\lambda}-\mathbf{x}_i\mathbf{x}_i^{\top}
\right)
\widehat{\mathbf{W}}_{\lambda}^{(-i)}
=
\mathbf{X}^{\top}\mathbf{Y}
-
\mathbf{x}_i\mathbf{y}_i^{\top}.\label{eq:reduced}
\end{equation}
The superscript $(-i)$ indicates that
observation $i$ is excluded when fitting the prediction head. Define the corresponding leave-one-out score vector by:
\[
\mathbf{s}_i^{(-i)}(\lambda)
=
\left(\widehat{\mathbf{W}}_{\lambda}^{(-i)}\right)^{\top}
\mathbf{x}_i.
\]
Next, we rearrange the reduced-data normal equation given in Equation \eqref{eq:reduced} and subtract
the full-data normal equation presented in Equation \eqref{eq:full} to get:
\[
\mathbf{A}_{\lambda}
\left(
\widehat{\mathbf{W}}_{\lambda}^{(-i)}
-
\widehat{\mathbf{W}}_{\lambda}
\right)
=
\mathbf{x}_i
\left(
\mathbf{s}_i^{(-i)}(\lambda)-\mathbf{y}_i
\right)^{\top}.
\]
Multiplying by $\mathbf{A}_{\lambda}^{-1}$ and evaluating
the change in the prediction head at $\mathbf{x}_i$ yields:
\begin{align*}
\mathbf{s}_i^{(-i)}(\lambda)-\mathbf{s}_i(\lambda)
&=
\left(
\widehat{\mathbf{W}}_{\lambda}^{(-i)}
-
\widehat{\mathbf{W}}_{\lambda}
\right)^{\top}\mathbf{x}_i
\\
&=
\left(
\mathbf{s}_i^{(-i)}(\lambda)-\mathbf{y}_i
\right)
\mathbf{x}_i^{\top}\mathbf{A}_{\lambda}^{-1}\mathbf{x}_i
\\
&=
h_i(\lambda)
\left(
\mathbf{s}_i^{(-i)}(\lambda)-\mathbf{y}_i
\right).
\end{align*}
Collecting the terms involving
$\mathbf{s}_i^{(-i)}(\lambda)$ therefore gives the exact
leave-one-out identity:
\begin{equation}
\mathbf{s}_i^{(-i)}(\lambda)
=
\frac{
\mathbf{s}_i(\lambda)-h_i(\lambda)\mathbf{y}_i
}{
1-h_i(\lambda)
}.
\label{eq:loo_scores}
\end{equation}

Thus, the fitted score vector $\mathbf{s}_i(\lambda)$ and a single leverage score $h_i(\lambda)$
determine the prediction that would be obtained if observation
$i$ were excluded from the head-fitting step.

To verify that the denominators are positive, let
$\mathbf{X}=\mathbf{U}\boldsymbol{\Sigma}\mathbf{V}^{\top}$
be the compact singular value decomposition (SVD), where
$r=\operatorname{rank}(\mathbf{X})$ and
$\sigma_1,\ldots,\sigma_r$ are its singular values.
Then, we have:
\[
\mathbf{H}_{\lambda}
=
\mathbf{U}\operatorname{diag}\!\left(
\frac{\sigma_1^2}{\sigma_1^2+\lambda},
\ldots,
\frac{\sigma_r^2}{\sigma_r^2+\lambda}
\right)\mathbf{U}^{\top}.
\]
Because $\lambda>0$, all eigenvalues of
$\mathbf{H}_{\lambda}$ lie in $[0,1)$. Its diagonal entries
therefore satisfy:
\[
0\le h_i(\lambda)<1,
\qquad i=1,\ldots,n.
\]
Moreover, since $\mathbf{A}_\lambda^{-1}$ is positive definite,
$h_i(\lambda)=\mathbf{x}_i^\top\mathbf{A}_\lambda^{-1}\mathbf{x}_i>0$
whenever $\mathbf{x}_i\ne\mathbf{0}$.. Equation~\eqref{eq:loo_scores} is consequently well defined. Finally, define the following diagonal matrix:
\[
\mathbf{D}_{\lambda}
=
\operatorname{diag}\bigl(
h_1(\lambda),\ldots,h_n(\lambda)
\bigr).
\]
Stacking the transposed leave-one-out score vectors as rows gives:
\begin{equation}
\mathbf{S}_{\lambda}^{\mathrm{LOO}}
=
(\mathbf{I}_n-\mathbf{D}_{\lambda})^{-1}
\left(
\mathbf{S}_{\lambda}-\mathbf{D}_{\lambda}\mathbf{Y}
\right).
\label{eq:loo_matrix} 
\end{equation}

Furthermore,
the Cholesky factorization
$\mathbf{A}_{\lambda}=\mathbf{L}_{\lambda}\mathbf{L}_{\lambda}^{\top}$
used to fit the ridge head for computing $\widehat{\mathbf{W}}_{\lambda}$ also provides all required diagonal entries of
$\mathbf{H}_{\lambda}$ without forming this $n\times n$ matrix.
Note that, we have:
\[
h_i(\lambda)
=
\mathbf{x}_i^{\top}\mathbf{L}_{\lambda}^{-\top}
\mathbf{L}_{\lambda}^{-1}\mathbf{x}_i
=
\|\mathbf{L}_{\lambda}^{-1}\mathbf{x}_i\|_2^2.
\]
Solve the following triangular system:
\[
\mathbf{L}_{\lambda}\mathbf{R}_{\lambda}
=
\mathbf{X}^{\top},
\qquad
\mathbf{R}_{\lambda}\in\mathbb{R}^{d\times n}.
\]
The leverage scores are the squared
column norms:
\begin{equation}
h_i(\lambda)
=
\sum_{a=1}^{d}(\mathbf{R}_{\lambda})_{ai}^2, \quad i=1,\ldots,n.
\label{eq:cholesky_leverages}
\end{equation}
 Thus, one
Cholesky factorization per value of $\lambda$ supports both
fitting the head and computing all leave-one-out scores $\mathbf{S}_{\lambda}^{\mathrm{LOO}}$, without explicitly forming
the $n\times n$ hat matrix or fitting $n$ separate heads.

Finally, forming the Gram matrix \(\mathbf X^\top\mathbf X\) costs \(\mathcal O(nd^2)\), since each of its entries is a dot product of length \(n\). For a given regularization parameter \(\lambda\), the Cholesky factorization of \(\mathbf{A}_{\lambda}\) requires approximately \(d^3/3\) floating-point operations. We reuse this factorization to solve for the classifier weights in \(\mathcal O(d^2K)\) operations and compute all \(n\) leverage scores in \(\mathcal O(nd^2)\) operations via a triangular solve with \(n\) right-hand sides. Forming \(\mathbf X^\top\mathbf Y\) and computing the fitted scores each cost \(\mathcal O(ndK)\), and applying the leave-one-out formula costs an additional \(\mathcal O(nK)\). Therefore, the overall cost of obtaining the leave-one-out scores is \(\mathcal O(nd^2+d^3+ndK+d^2K)\). When \(n\gg d\) and \(K\ll d\), the cost is dominated by forming the Gram matrix and computing the leverage scores, giving an overall complexity of \(\mathcal O(nd^2)\). Although the Cholesky factorization scales cubically with \(d\), its cost is manageable for the feature dimensions used here. For example, both modern architectures ViT-B/16 and Swin-V2-T produce \(d=768\) features (cf.~Section \ref{sec:experiments}).

\subsection{Proposed Calibration and Regularization Selection}
\label{sec:loo_selection}

For a fixed $\lambda$, we estimate the target scale from the leave-one-out scores, which is given in Equation \eqref{eq:loo_matrix}.
Let $s_{ik}^{(-i)}(\lambda)$ denote the $k$-th component of
$\mathbf{s}_i^{(-i)}(\lambda)$. 
The corresponding probability of class $k$ when applying the softmax function is:
\[
p_{ik}^{(-i)}(\lambda,c)
=\frac{\exp\big(c\,s_{ik}^{(-i)}(\lambda)\big)}
{\sum_{j=1}^{K}\exp\big(c\,s_{ij}^{(-i)}(\lambda)\big)},
\qquad c>0,
\]
and the leave-one-out negative log-likelihood can be written as:
\begin{align}
\mathcal{L}_{\mathrm{LOO}}(\lambda,c)
&=-\sum_{i=1}^{n}\log p_{i,y_i}^{(-i)}(\lambda,c)
\nonumber\\
&=\sum_{i=1}^{n}\left[
\log\!\left(\sum_{j=1}^{K}\exp(c\,s_{ij}^{(-i)}(\lambda))\right)
-c\,s_{i,y_i}^{(-i)}(\lambda)\right].
\label{eq:loo_nll}
\end{align}
This loss can be evaluated using a numerically stable log-sum-exp computation \cite{blanchard2021accurately}.
For fixed $\lambda$, it is convex in $c$, since each summand is the sum of
a convex log-sum-exp term and a linear term. Estimating the scale is therefore
a one-dimensional numerical optimization problem; it does not generally
have a closed-form solution.

A practical formulation
restricts the search to a prescribed interval
$\mathcal{C}=[c_{\min},c_{\max}]$, where
$0<c_{\min}<c_{\max}<\infty$, and defines:
\begin{equation}
c^{\star}(\lambda)\in\argmin_{c\in\mathcal{C}}
\mathcal{L}_{\mathrm{LOO}}(\lambda,c).
\label{eq:loo_scale}
\end{equation}

Furthermore, the same criterion can select the regularization parameter $\lambda$ as well as the calibration scale.
For a prescribed candidate set $\Lambda\subset(0,\infty)$, define:
\begin{equation}
\lambda^{\star}\in\argmin_{\lambda\in\Lambda}
\mathcal{L}_{\mathrm{LOO}}\bigl(\lambda,c^{\star}(\lambda)\bigr),
\qquad
c^{\star}=c^{\star}(\lambda^{\star}).
\label{eq:loo_lambda_selection}
\end{equation}

After selecting these two parameters, the final prediction head is:
\[
\widehat{\mathbf{W}}_{\lambda^{\star},c^{\star}}
=c^{\star}\widehat{\mathbf{W}}_{\lambda^{\star}}.
\]
For a new input with feature vector $\mathbf{x}$,
the predicted probability vector has the following form: $\operatorname{softmax}\!\left(
c^{\star}\widehat{\mathbf{W}}_{\lambda^{\star}}^{\top}\mathbf{x}
\right)$.
Thus, leave-one-out scores are used to select the calibration scale and, optionally,
the regularization parameter, while all labeled training observations
contribute to the final head. This avoids reserving a separate calibration
set. 


\section{Experimental Evaluation}
\label{sec:experiments}

In this section, we conduct a comprehensive empirical evaluation of analytic ridge adaptation and the proposed leave-one-out calibration approach on two remote sensing image classification datasets: AIDERv2 and EuroSAT. 

\begin{figure}[htbp!]
    \centering
    \includegraphics[width=\linewidth]{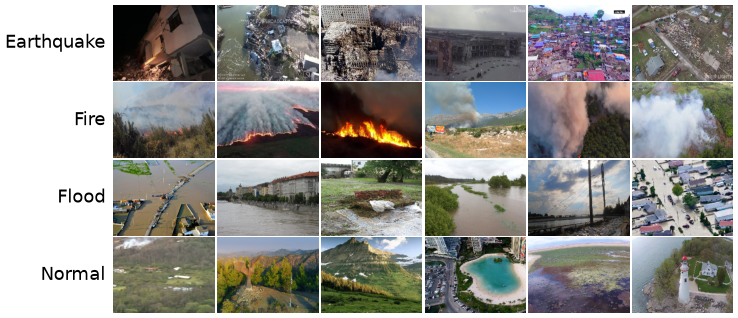}
    \caption{Representative images from each class (row) in the AIDERv2 dataset.}
    \label{fig:aider}
\end{figure}

AIDERv2 contains 16,723 aerial images across four classes: earthquake/collapsed buildings, flood, wildfire/fire, and normal scenes without disasters; representative images are shown in Figure \ref{fig:aider}. This dataset provides a relevant testbed for evaluating predictive calibration, as reliable confidence estimates are particularly important in disaster monitoring and response. It includes predefined training, testing, and validation splits containing 13,399, 1,654, and 1,670 images, respectively. We use the validation split as a held-out calibration set.

EuroSAT is a standard benchmark for land-use and land-cover classification, comprising 27,000 labeled satellite images across ten classes, such as Forest, Highway, and Industrial. For our experiments, we randomly partition this dataset into training, testing, and calibration sets containing 18,900, 4,050, and 4,050 images, respectively. We emphasize that our proposed analytic calibration framework does not require a separate calibration set. We include such a set in this section to enable a fair comparison with standard temperature scaling. We also conduct an ablation study to demonstrate the importance of removing each observation's influence on its own fitted scores when estimating the scaling factor.

We use four pretrained image classification models: ViT-B/16 \cite{dosovitskiy2021an}, Swin-V2-T \cite{9879380}, MobileNet-V2 \cite{8578572}, and VGG-19 \cite{muhammad2018pre}. These models span convolutional and transformer-based architectures, allowing us to examine the predictive utility of their extracted features alongside their computational costs. Their different feature dimensions also allow us to investigate whether higher-dimensional representations necessarily yield better classification performance. All models are obtained from the pretrained model collection in TorchVision. We replace their final classification layers, originally designed to predict 1,000 ImageNet classes, with identity mappings to extract feature representations. We use a batch size of 64 for feature extraction in all experiments.

For each backbone, we compare four variants of analytic ridge classification: (1) uncalibrated predictions, obtained by applying softmax to the original ridge scores; (2) held-out temperature scaling, which selects the temperature parameter $T$ by minimizing the negative log-likelihood on a separate calibration set; (3) in-sample scaling, which selects the scaling parameter $c$ by minimizing the negative log-likelihood on the fitted training scores $\mathbf{S}_{\lambda}$; and (4) the proposed leave-one-out scaling, which selects the scaling parameter $c$ by minimizing the negative log-likelihood on analytic leave-one-out scores. 

We evaluate all four methods on the corresponding test sets. While prior work on ridge classifiers has primarily emphasized classification accuracy, our evaluation also provides a detailed analysis of their probabilistic predictions and calibration. We therefore report classification accuracy, negative log-likelihood (NLL), expected calibration error (ECE), and the Brier score. Accuracy measures the proportion of correctly classified examples, while NLL assesses the probability assigned to the true class and strongly penalizes confident incorrect predictions. ECE measures the discrepancy between predicted confidence and empirical accuracy across confidence bins. The Brier score measures the squared Euclidean distance between the predicted class-probability vector and the one-hot label vector, averaged over test examples. Higher accuracy and lower NLL, ECE, and Brier scores indicate better performance. Together, these metrics assess the quality of the predicted probabilities.

All experiments are conducted on a MacBook equipped with an Apple M2 Max processor, demonstrating the feasibility of the proposed approach on consumer hardware without requiring a high-end discrete GPU. We separately report the time required to extract features, solve the regularized least-squares problem for $\widehat{\mathbf{W}}_{\lambda}$, and compute the leave-one-out score matrix $\mathbf{S}_{\lambda}^{\mathrm{LOO}}$ to find the optimal value of $c$. We also report the combined time for the latter two steps. For comparison, we measure the computational cost of linear probing, which optimizes the classifier weights using gradient-based methods. A common implementation freezes the backbone parameters but still performs forward passes through the backbone at every training epoch. To ensure a fair computational comparison, we instead extract and cache the features once and reuse them for both methods. Linear probing therefore optimizes only the classifier weights using these cached features, avoiding repeated forward passes through the backbone.

\subsection{AIDERv2 Results}
\begin{figure}[htbp]
    \centering
\includegraphics[width=0.9\linewidth]{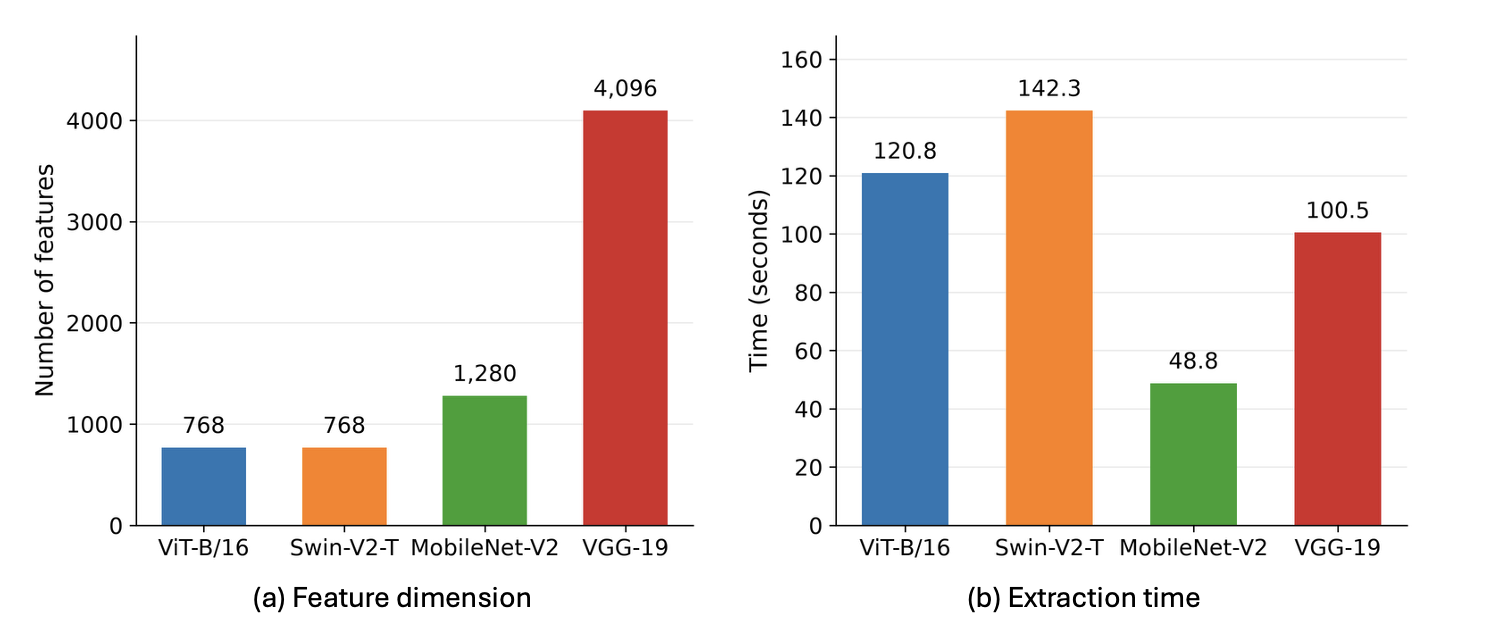}
    \caption{(a) Feature dimension and (b) feature-extraction time across all AIDERv2 splits for four pretrained backbones.}
\label{fig:aider_features}
\end{figure}

We first report the time required to extract features across the training, testing, and calibration splits of AIDERv2 using each of the four backbones, together with the resulting feature dimensions, as shown in Figure~\ref{fig:aider_features}. Both transformer-based models produce representations with $d=768$, while MobileNet-V2 and VGG-19 produce representations with $d=1,\!280$ and $d=4,\!096$, respectively. These architectures differ in their computational requirements: MobileNet-V2 uses depthwise separable convolutions for efficient inference on mobile devices, the transformer-based models employ attention operations and feed-forward layers, and VGG-19 uses a deep stack of convolutional layers followed by fully connected layers. Hence,  MobileNet-V2 has the shortest feature-extraction time at approximately 49 seconds, while Swin-V2-T has the longest at approximately 142 seconds.

Feature extraction constitutes a one-time upfront cost shared by analytic ridge adaptation and linear probing. Once computed, the feature matrices are cached and reused for classifier fitting, calibration, and hyperparameter selection, without additional forward passes through the backbone. We therefore report feature-extraction time separately to distinguish this shared cost from the subsequent adaptation and calibration costs. 

Next, Table~\ref{tab:aiderv2_calibration} presents the evaluation metrics for the four variants of analytic ridge classification with fixed $\lambda=100$. For a fixed ridge classifier, positive target scaling or temperature scaling preserves the ordering of the class scores and therefore leaves the predicted labels and accuracy unchanged. Swin-V2-T achieves the highest accuracy at 0.9740, followed by ViT-B/16 at 0.9661, while MobileNet-V2 and VGG-19 achieve 0.9492 and 0.9516, respectively. Although the convolutional backbones produce higher-dimensional features, these representations do not yield higher classification accuracy. In this experiment, the transformer-based backbones provide more compact representations with better classification performance, illustrating that feature dimensionality alone does not determine predictive utility.
\begin{table*}[t]
\centering
\caption{Classification and calibration performance on AIDERv2.
Higher accuracy and lower NLL, ECE, and Brier scores are better.
The scaling parameters satisfy $T=1/c$.}
\label{tab:aiderv2_calibration}
\small
\setlength{\tabcolsep}{5pt}
\begin{tabular}{llcccccc}
\toprule
Model & Method & $c$ & $T$
& Accuracy $\uparrow$ & NLL $\downarrow$
& ECE $\downarrow$ & Brier $\downarrow$ \\
\midrule

\multirow{4}{*}{ViT-B/16}
& Uncalibrated
& 1.0000 & 1.0000 & \multirow{4}{*}{0.9661}
& 0.8467 & 0.5298 & 0.4344 \\
& Held-out temperature scaling
& 8.6236 & 0.1160 &
& 0.0966 & 0.0084 & 0.0505 \\
& In-sample scaling
& 10.0455 & 0.0995 &
& 0.0944 & 0.0059 & 0.0500 \\
& LOO scaling (ours)
& 8.8773 & 0.1126 &
& 0.0958 & 0.0067 & 0.0503 \\
\midrule

\multirow{4}{*}{Swin-V2-T}
& Uncalibrated
& 1.0000 & 1.0000 & \multirow{4}{*}{0.9740}
& 0.8413 & 0.5356 & 0.4309 \\
& Held-out temperature scaling
& 8.7926 & 0.1137 &
& 0.0897 & 0.0099 & 0.0449 \\
& In-sample scaling
& 10.5260 & 0.0950 &
& 0.0897 & 0.0087 & 0.0445 \\
& LOO scaling (ours)
& 9.4406 & 0.1059 &
& 0.0891 & 0.0063 & 0.0447 \\
\midrule

\multirow{4}{*}{MobileNet-V2}
& Uncalibrated
& 1.0000 & 1.0000 & \multirow{4}{*}{0.9492}
& 0.8740 & 0.5222 & 0.4516 \\
& Held-out temperature scaling
& 8.6651 & 0.1154 &
& 0.1428 & 0.0096 & 0.0761 \\
& In-sample scaling
& 9.6931 & 0.1032 &
& 0.1434 & 0.0101 & 0.0763 \\
& LOO scaling (ours)
& 8.4296 & 0.1186 &
& 0.1431 & 0.0107 & 0.0761 \\
\midrule

\multirow{4}{*}{VGG-19}
& Uncalibrated
& 1.0000 & 1.0000 & \multirow{4}{*}{0.9516}
& 0.8538 & 0.5151 & 0.4386 \\
& Held-out temperature scaling
& 7.6256 & 0.1311 &
& 0.1554 & 0.0074 & 0.0764 \\
& In-sample scaling
& 11.1626 & 0.0896 &
& 0.1757 & 0.0233 & 0.0783 \\
& LOO scaling (ours)
& 7.5434 & 0.1326 &
& 0.1553 & 0.0091 & 0.0764 \\
\bottomrule
\end{tabular}
\end{table*}

For context, Kose and Zhou \cite{kose2025adversarial} reported a classification accuracy of 0.9325 on a balanced subset of AIDERv2 by fine-tuning an ImageNet-pretrained ResNet-50 using gradient-based optimization for 20 epochs. Although the experimental protocols differ, our results demonstrate that analytic adaptation can achieve competitive classification accuracy without iterative gradient computations or updates to the pretrained backbone.

Furthermore, Table~\ref{tab:aiderv2_calibration} shows that the uncalibrated ridge classifiers exhibit relatively high NLL, ECE, and Brier scores across all four backbones, indicating that high classification accuracy does not necessarily translate into reliable predictive probabilities. Held-out temperature scaling substantially improves all three metrics, reducing ECE by approximately two orders of magnitude. However, this approach requires a separate calibration set, which may not always be available. We therefore consider two alternatives that use only the training data: in-sample scaling, based on the fitted training scores, and leave-one-out scaling, based on scores that analytically remove each sample's influence on its own prediction.

Across all four backbones, the scaling parameter $c$ selected by leave-one-out scaling is closer to that obtained using held-out temperature scaling than the parameter selected by in-sample scaling. In-sample scaling consistently selects larger values of $c$, producing sharper predictive distributions. This behavior is consistent with the optimistic nature of fitted training scores: because each sample contributes to fitting the classifier, its score tends to align more closely with its target than it would under out-of-sample prediction. Minimizing NLL on these scores can therefore favor excessive sharpening. On the other hand, leave-one-out scaling is able to effectively remove this self-influence and provides a more representative basis for selecting the scale for unseen examples. Although in-sample scaling performs well for some backbones, its limitations are particularly apparent for VGG-19, where it yields higher NLL, ECE, and Brier scores than either held-out temperature scaling or leave-one-out scaling.

Another alternative to leave-one-out scaling is to use cross-validation to obtain out-of-sample scores for estimating the scaling parameter $c$. Although this approach also eliminates the need for a separate calibration set, it has two limitations. First, it requires multiple classifier fits, one for each fold, followed by an additional fit on the entire training dataset. Second, the estimated scaling parameter depends on the particular partition of the training data. To examine this dependence, we perform five-fold cross-validation using 20 different random stratified partitions. Across the four backbones, the standard deviation of the estimated $c$ ranges from 0.0277 to 0.0438. Moreover, the mean estimated scaling parameter is consistently smaller than that obtained using leave-one-out scaling, potentially reflecting the smaller training sets used to generate out-of-sample scores in cross-validation. In contrast, the proposed analytic leave-one-out approach provides a deterministic estimate of $c$ for fixed features and regularization, requiring only a single classifier fit and no random data partitioning.

\begin{figure}[htbp]
    \centering
\includegraphics[width=0.9\linewidth]{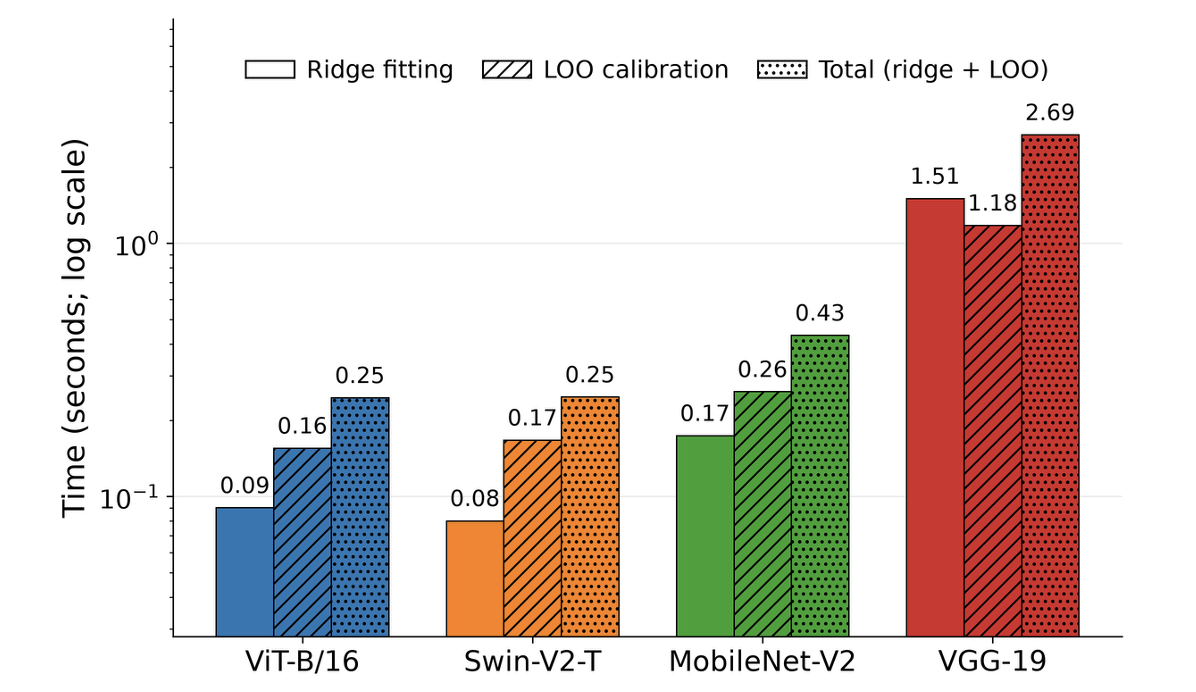}
    \caption{Runtime for solving the regularized least-squares problem, computing leave-one-out scores, and selecting the optimal scaling parameter $c$ on AIDERv2.}
    \label{fig:aider_time}
\end{figure}

We next examine the computational cost of the proposed leave-one-out calibration framework. Figure~\ref{fig:aider_time} reports, for each backbone, the time required to solve the regularized least-squares problem, compute the analytic leave-one-out scores and select the scaling parameter $c$, and complete these steps in total. The cost of fitting the ridge classifier depends on the feature dimension $d$ and is lower for the transformer-based backbones than for the convolutional backbones in these experiments. For the transformer-based models, fitting and leave-one-out calibration together take approximately 0.25 seconds, indicating that the additional cost is small once features have been extracted. Even for VGG-19, which has the highest feature dimension, the total time is approximately 2.69 seconds. This efficiency follows from computing leave-one-out scores analytically, without repeatedly refitting the classifier, and selecting $c$ through a one-dimensional convex optimization problem. In these experiments, the combined fitting and calibration cost is comparable to that of a single ridge fit on the full training set. By contrast, a direct implementation of leave-one-out calibration would require 13,399 separate fits, each omitting one training example.

In the next experiment, we examine the joint selection of the regularization parameter $\lambda$ and the target scale $c$. We consider the search grid $\lambda \in \{10^{-4},10^{-3},10^{-2},10^{-1},1,10^{1},10^{2},10^{3},10^{4}\}$. For each candidate $\lambda$, we optimize $c$ using the analytic leave-one-out scores and then select the pair that achieves the lowest leave-one-out NLL. This procedure uses only the training data and requires no separate calibration set. Table~\ref{tab:aiderv2_lambda_selection} reports the selected parameters, the corresponding temperature $T=1/c$, and the test-set evaluation metrics for each backbone.

\begin{table*}[h]
\centering
\caption{Test performance on AIDERv2 after jointly selecting $\lambda$
and $c$.}
\label{tab:aiderv2_lambda_selection}
\small
\setlength{\tabcolsep}{5pt}
\begin{tabular}{lccccccc}
\toprule
Model & Selected $\lambda$ & $c$ & $T$
& Accuracy $\uparrow$ & NLL $\downarrow$
& ECE $\downarrow$ & Brier $\downarrow$ \\
\midrule
ViT-B/16
& 0.01 & 8.7382 & 0.1144
& 0.9686 & 0.0954 & 0.0089 & 0.0495 \\
Swin-V2-T
& 100 & 9.4406 & 0.1059
& 0.9740 & 0.0891 & 0.0063 & 0.0447 \\
MobileNet-V2
& 100 & 8.4296 & 0.1186
& 0.9492 & 0.1431 & 0.0107 & 0.0761 \\
VGG-19
& 100 & 7.5434 & 0.1326
& 0.9516 & 0.1553 & 0.0091 & 0.0764 \\
\bottomrule
\end{tabular}
\end{table*}

The procedure selects $\lambda=100$ for Swin-V2-T, MobileNet-V2, and VGG-19, recovering the results obtained with the fixed regularization parameter in the previous experiment. For ViT-B/16, it selects the smaller value $\lambda=0.01$, yielding a modest increase in accuracy from 0.9661 to 0.9686. Test NLL and Brier score also decrease slightly, from 0.0958 to 0.0954 and from 0.0503 to 0.0495, respectively, while ECE increases from 0.0067 to 0.0089. Thus, joint selection provides a data-driven choice of regularization and scaling without a held-out calibration set, although minimizing leave-one-out NLL does not guarantee improvement in every test metric.

\begin{figure}[htbp!]
    \centering
\includegraphics[width=\linewidth]{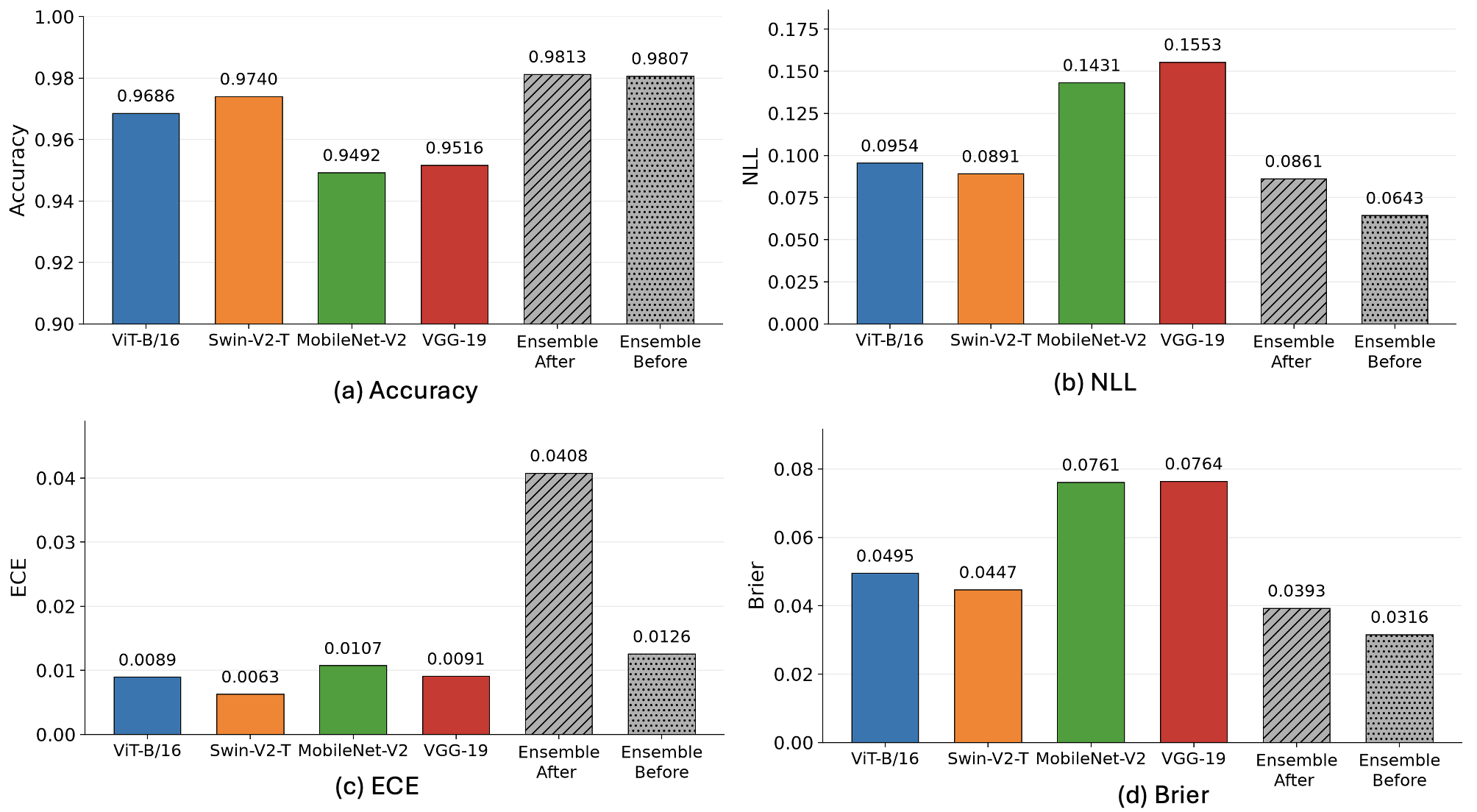}
    \caption{Performance of individual classifiers and ensembles on AIDERv2.}
\label{fig:aider_ensemble}
\end{figure}

Once calibrated predictions are available from the individual backbones, a natural question is whether their representations provide complementary information that can improve ensemble performance \cite{lakshminarayanan2017simple,ju2018relative}. We examine two standard aggregation strategies: score averaging and probability averaging. In score averaging, we first average the calibrated class-score vectors across the four classifiers and then apply softmax to obtain a single probability vector. In probability averaging, we first apply softmax to each classifier's calibrated scores and then average the resulting probability vectors. Thus, the former combines scores, whereas the latter combines probabilities, with equal weight assigned to each classifier in both cases. Because softmax is nonlinear, these operations generally produce different predictions. We label these strategies ``Ensemble Before'' and ``Ensemble After,'' respectively, in Figure~\ref{fig:aider_ensemble}.

Both strategies improve classification accuracy over all individual classifiers. Averaging after softmax achieves the highest accuracy of 0.9813, closely followed by averaging before softmax at 0.9807, compared with 0.9740 for the best individual backbone, Swin-V2-T. Both ensembles also reduce NLL and Brier score, with averaging before softmax achieving the lowest values of 0.0643 and 0.0316, respectively. These results suggest that the backbones provide complementary predictive information, despite differences in their individual performance.

However, these improvements do not extend to ECE. Averaging after softmax increases ECE to 0.0408, while averaging before softmax yields a smaller ECE of 0.0126, which remains higher than those of the individual classifiers. Thus, combining individually calibrated classifiers does not necessarily preserve calibration. In this experiment, averaging before softmax offers nearly the same accuracy as averaging after softmax, together with lower NLL, ECE, and Brier score.

\begin{figure}[htbp!]
    \centering
\includegraphics[width=0.95\linewidth]{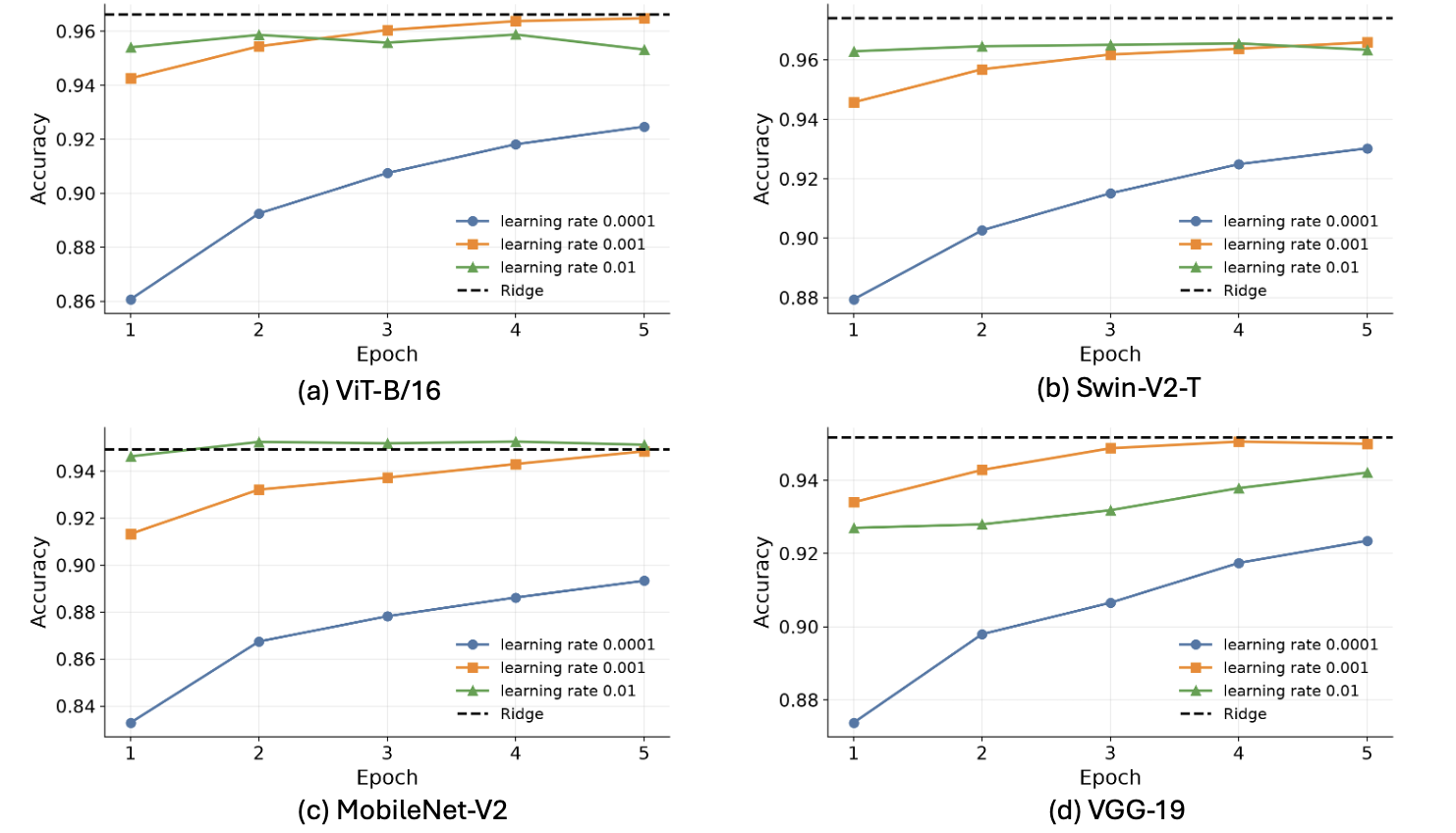}
    \caption{Accuracy of linear probing across learning rates and training epochs on AIDERv2. Dashed lines indicate the corresponding analytic ridge baselines.}
    \label{fig:aider_lp}
\end{figure}

Finally, we compare analytic ridge adaptation with gradient-based linear probing. Both methods use the same cached features, extracted once from each frozen backbone, so this comparison excludes repeated forward passes through the backbone. Figure~\ref{fig:aider_lp} reports linear-probing accuracy over five training epochs for learning rates of $10^{-4}$, $10^{-3}$, and $10^{-2}$, together with the corresponding ridge baseline. Linear probing achieves competitive accuracy, but its performance depends on both the learning rate and the number of training epochs. The smallest learning rate converges slowly across all four backbones, while larger learning rates yield faster improvements but do not consistently produce the best results. Within the evaluated settings, ridge classification outperforms linear probing for ViT-B/16, Swin-V2-T, and VGG-19. For MobileNet-V2, linear probing with a learning rate of $10^{-2}$ slightly exceeds the ridge baseline. These results demonstrate that analytic ridge adaptation provides competitive accuracy without selecting a learning rate or training duration.

\begin{figure}[htbp]
    \centering
\includegraphics[width=0.7\linewidth]{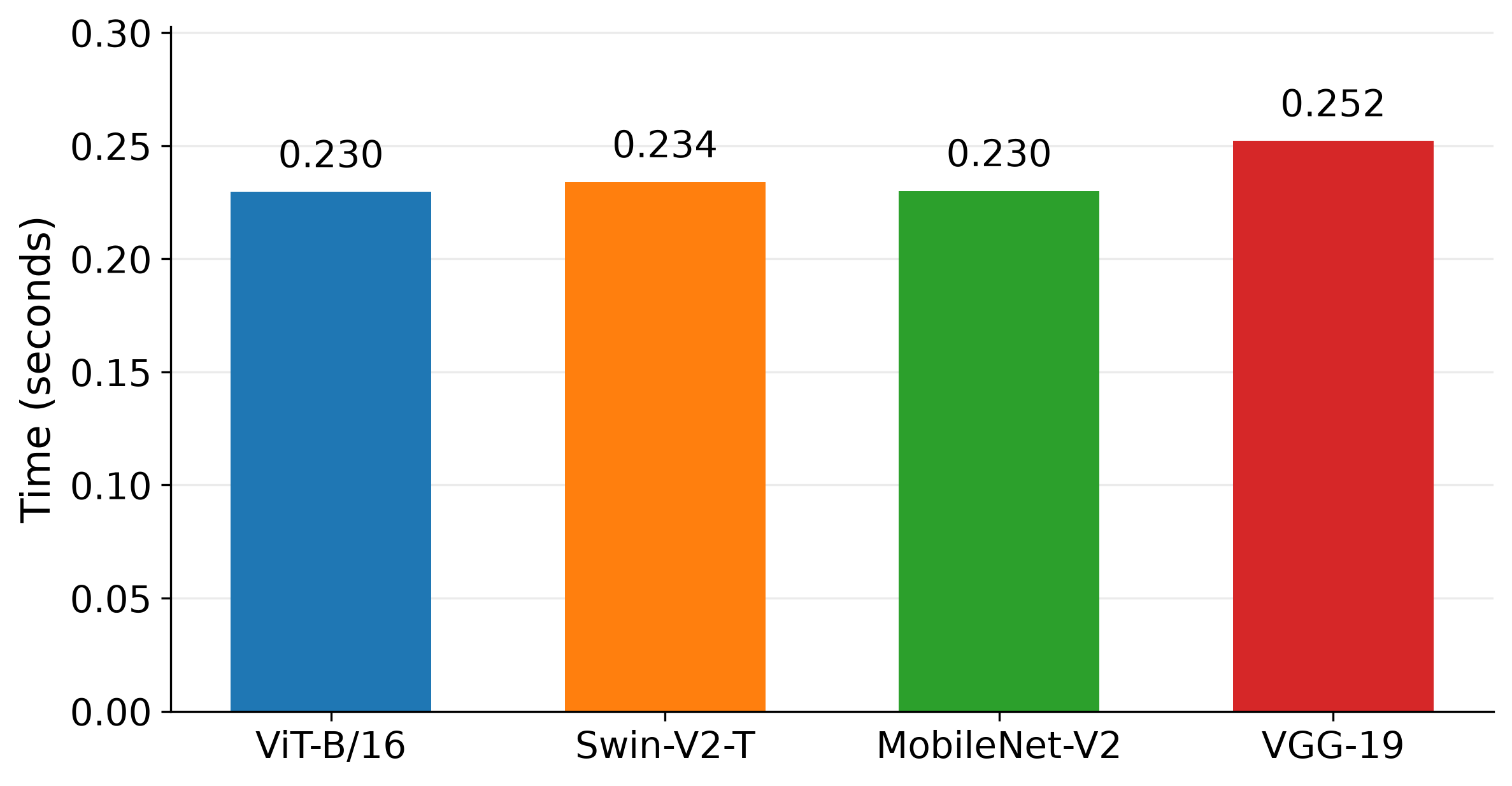}
    \caption{Per-epoch training time for linear probing on AIDERv2 using cached features.}
\label{fig:aider_lp_time}
\end{figure}

Figure~\ref{fig:aider_lp_time} reports the per-epoch cost of linear probing, which ranges from 0.230 to 0.252 seconds across the four backbones. For the transformer-based backbones, a single probing epoch therefore costs approximately as much as the complete ridge-fitting and leave-one-out calibration procedure. Multiple epochs and learning-rate trials further increase the cost of linear probing. This timing advantage is not uniform across backbones: for VGG-19, ridge fitting and calibration require approximately 2.69 seconds, exceeding the cost of the five probing epochs considered here. Nevertheless, the ridge procedure also includes calibration, whereas the probing times account only for classifier training.

We focus the comparison with gradient-based adaptation methods on classification accuracy and computational cost, rather than the quality of probabilistic predictions as measured by NLL, ECE, and the Brier score. Extending this comparison to calibration would require either reserving a separate calibration set for standard temperature scaling or generating out-of-sample predictions from the training data. In particular, obtaining exact leave-one-out predictions for a gradient-based linear probe would require training $n=13,\!399$ separate classifiers, each with one training example excluded. In contrast, the proposed analytic ridge formulation recovers all leave-one-out scores from a single classifier fit, thereby enabling efficient calibration without sacrificing training data or repeatedly fitting the prediction head.

We also acknowledge that strategies such as learning-rate scheduling, gradient averaging, and longer training may improve accuracy of linear probing.
Taken together, these experiments demonstrate a practical advantage of analytic ridge adaptation: competitive classification accuracy and efficient calibration using only the training data, without iterative classifier training or learning-rate tuning.

\subsection{EuroSAT Results}
\begin{figure}[htbp]
    \centering
\includegraphics[width=0.9\linewidth]{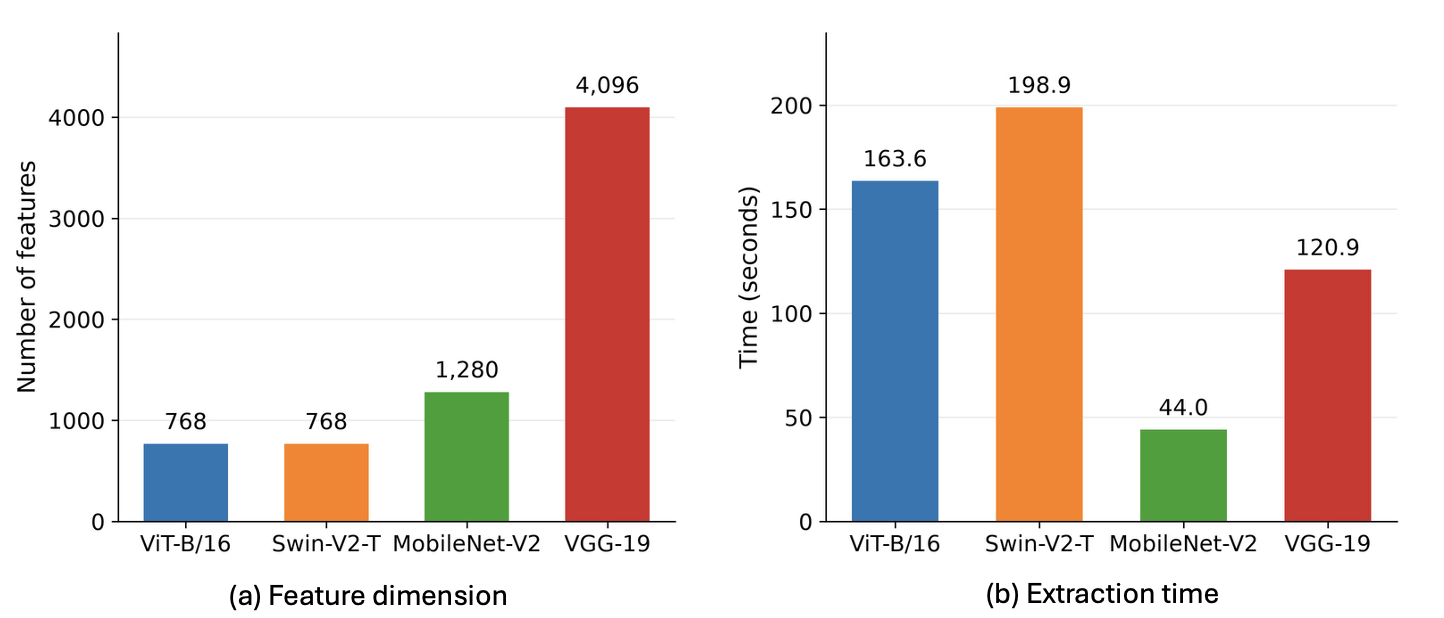}
    \caption{(a) Feature dimension and (b) feature-extraction time on EuroSAT.}
\label{fig:eurosat_features}
\end{figure}

We next evaluate the framework on EuroSAT to examine whether the findings on AIDERv2 extend to satellite-based land-use and land-cover classification. Figure \ref{fig:eurosat_features} summarizes the feature dimensions and extraction times for the same four pretrained backbones. The feature dimensions remain unchanged because they are determined by the backbone architectures. Across all EuroSAT splits, MobileNet-V2 requires the least extraction time at 44.0 seconds, followed by VGG-19 at 120.9 seconds, ViT-B/16 at 163.6 seconds, and Swin-V2-T at 198.9 seconds. Notably, VGG-19 produces the highest-dimensional representations while requiring less extraction time than either transformer-based backbone. This distinction highlights that the cost of generating features is governed by the backbone computation, whereas the subsequent ridge-fitting and calibration costs depend on the dimensions of the extracted feature matrix. As in the AIDERv2 experiments, these features are cached, so the extraction cost is incurred only once and is shared by analytic ridge adaptation and linear probing.

Compared with AIDERv2, feature-extraction times increase for all backbones except MobileNet-V2. These differences should be interpreted in light of both dataset size and image-loading overhead. EuroSAT contains more images, but its source images are smaller than those in AIDERv2 (\(64\times64\) versus \(224\times224\) pixels). Moreover, the reported times measure the complete feature-extraction pipeline, including data access, image decoding, and preprocessing, in addition to backbone inference. 

Table \ref{tab:eurosat_calibration} reports classification and calibration performance on EuroSAT with $\lambda = 100$. ViT-B/16 achieves the highest accuracy at 0.9590, followed by Swin-V2-T at 0.9541, reversing the ordering of the two transformer-based backbones observed on AIDERv2. Despite these strong classification results, the uncalibrated predictions exhibit substantial probability errors, with ECE ranging from 0.7267 to 0.7592. This discrepancy is even larger than on AIDERv2.

For context, Berg et al.~\cite{berg2022self} reported classification accuracies ranging from 0.9259 to 0.9559 on EuroSAT using gradient-based linear probing with various pretrained ResNet-18 backbones. Therefore, our results demonstrate that analytic ridge adaptation can achieve competitive classification accuracy without iterative gradient-based optimization of the prediction head.

Moreover, leave-one-out scaling substantially reduces NLL, ECE, and Brier score across all four backbones while preserving classification accuracy. Its performance closely matches held-out temperature scaling, demonstrating that the benefits observed on AIDERv2 extend to this ten-class satellite classification task without requiring a separate calibration set. In particular, leave-one-out scaling achieves lower ECE than held-out temperature scaling for every backbone, with values between 0.0062 and 0.0100. Differences in NLL and Brier score are generally small, with neither approach uniformly outperforming the other on these metrics.

The comparison with in-sample scaling also reveals an architecture-dependent pattern. Also, these results are specific to the data split used in our experiments, as this dataset does not provide predefined splits. For ViT-B/16, Swin-V2-T, and MobileNet-V2, in-sample scaling performs similarly to the other calibration methods. For VGG-19, however, its limitations remain apparent: leave-one-out scaling reduces NLL from 0.2300 to 0.2233, ECE from 0.0247 to 0.0100, and Brier score from 0.1075 to 0.1057. In-sample scaling selects a larger scale than leave-one-out scaling for every backbone, but the resulting gap in probabilistic performance is most pronounced for VGG-19. Together with the AIDERv2 results, this finding supports removing each training sample's self-influence when using training predictions to estimate the calibration scale.

\begin{table*}[t]
\centering
\caption{Classification and calibration performance on EuroSAT.}
\label{tab:eurosat_calibration}
\small
\setlength{\tabcolsep}{5pt}
\begin{tabular}{llcccccc}
\toprule
Model & Method & $c$ & $T$
& Accuracy $\uparrow$ & NLL $\downarrow$
& ECE $\downarrow$ & Brier $\downarrow$ \\
\midrule

\multirow{4}{*}{ViT-B/16}
& Uncalibrated
& 1.0000 & 1.0000 & \multirow{4}{*}{0.9590}
& 1.6345 & 0.7592 & 0.7156 \\
& Held-out temperature scaling
& 12.4229 & 0.0805 &
& 0.1320 & 0.0077 & 0.0636 \\
& In-sample scaling
& 12.4152 & 0.0805 &
& 0.1320 & 0.0077 & 0.0636 \\
& LOO scaling (ours)
& 11.7466 & 0.0851 &
& 0.1318 & 0.0074 & 0.0635 \\
\midrule

\multirow{4}{*}{Swin-V2-T}
& Uncalibrated
& 1.0000 & 1.0000 & \multirow{4}{*}{0.9541}
& 1.6393 & 0.7549 & 0.7169 \\
& Held-out temperature scaling
& 11.9358 & 0.0838 &
& 0.1394 & 0.0076 & 0.0677 \\
& In-sample scaling
& 12.2546 & 0.0816 &
& 0.1395 & 0.0072 & 0.0678 \\
& LOO scaling (ours)
& 11.5767 & 0.0864 &
& 0.1396 & 0.0062 & 0.0677 \\
\midrule

\multirow{4}{*}{MobileNet-V2}
& Uncalibrated
& 1.0000 & 1.0000 & \multirow{4}{*}{0.9412}
& 1.6605 & 0.7453 & 0.7235 \\
& Held-out temperature scaling
& 11.1504 & 0.0897 &
& 0.1860 & 0.0091 & 0.0889 \\
& In-sample scaling
& 11.4613 & 0.0873 &
& 0.1860 & 0.0094 & 0.0889 \\
& LOO scaling (ours)
& 10.8016 & 0.0926 &
& 0.1864 & 0.0078 & 0.0890 \\
\midrule

\multirow{4}{*}{VGG-19}
& Uncalibrated
& 1.0000 & 1.0000 & \multirow{4}{*}{0.9289}
& 1.6337 & 0.7267 & 0.7137 \\
& Held-out temperature scaling
& 10.1719 & 0.0983 &
& 0.2241 & 0.0151 & 0.1060 \\
& In-sample scaling
& 11.4381 & 0.0874 &
& 0.2300 & 0.0247 & 0.1075 \\
& LOO scaling (ours)
& 9.6856 & 0.1032 &
& 0.2233 & 0.0100 & 0.1057 \\
\bottomrule
\end{tabular}
\end{table*}

\begin{figure}[htbp!]
    \centering
\includegraphics[width=0.9\linewidth]{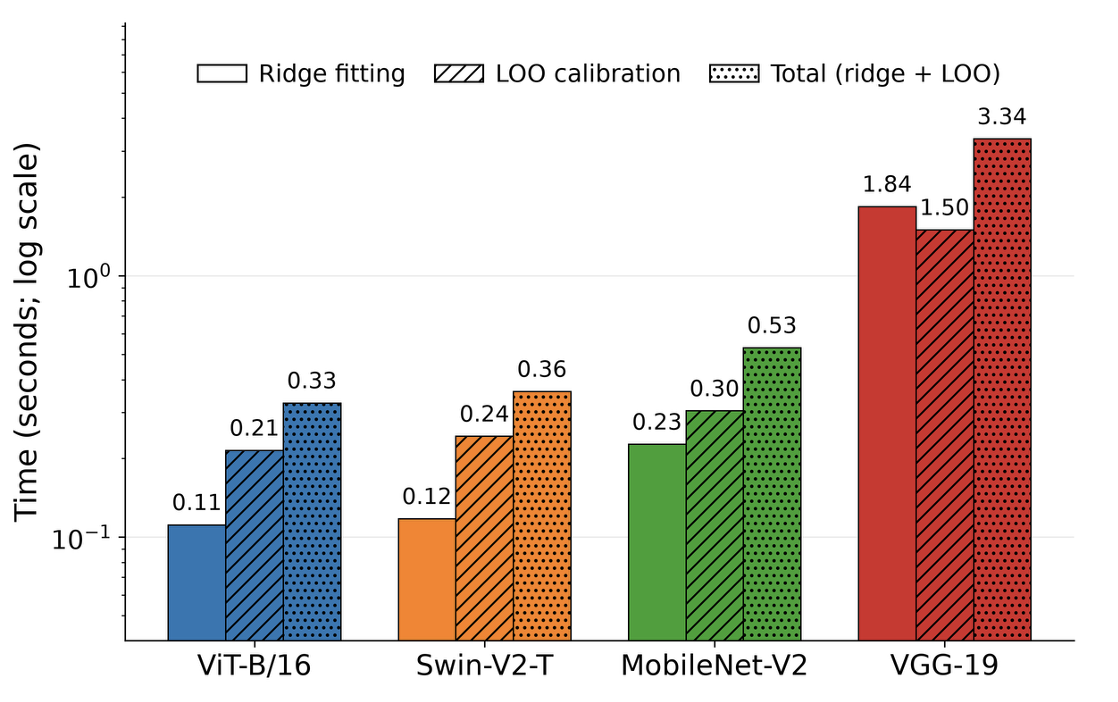}
    \caption{Runtime for solving the regularized least-squares problem, computing leave-one-out scores, and selecting the optimal scaling parameter $c$ on EuroSAT.}
    \label{fig:eurosat_time}
\end{figure}

Figure \ref{fig:eurosat_time} shows that ridge fitting and leave-one-out calibration remain computationally inexpensive on EuroSAT despite its larger training set. The combined runtime is 0.33 seconds for ViT-B/16, 0.36 seconds for Swin-V2-T, and 0.53 seconds for MobileNet-V2. VGG-19 requires 3.34 seconds, reflecting the greater cost of operating on its higher-dimensional feature matrix. These costs remain small relative to the feature-extraction times in Figure \ref{fig:eurosat_features}, emphasizing that most of the computation occurs before classifier fitting and calibration.

The additional cost of computing leave-one-out scores and selecting \(c\) ranges from 0.21 seconds for ViT-B/16 to 1.50 seconds for VGG-19. Thus, calibration adds a cost of the same order as a single ridge fit, while avoiding the 18,900 separate fits that direct leave-one-out refitting would require on EuroSAT. These results extend the computational findings on AIDERv2: once features are available, analytic leave-one-out calibration remains practical across all four backbones.

Table \ref{tab:eurosat_lambda_selection} presents the EuroSAT results after jointly selecting $\lambda$ and $c$ using leave-one-out NLL over the same regularization grid used for AIDERv2. The selected regularization parameters differ substantially across backbones: both transformer-based models favor \(\lambda = 10^{-4}\), MobileNet-V2 selects \(\lambda = 10\), and VGG-19 retains \(\lambda = 100\). Compared with AIDERv2, where three of the four backbones selected \(\lambda = 100\), these results highlight that the preferred regularization strength depends on both the pretrained representation and the downstream dataset. For the two transformer-based models, the selected value lies at the lower boundary of the search grid, indicating a preference for weak regularization within the evaluated range.

\begin{table*}[h]
\centering
\caption{Test performance on EuroSAT after jointly selecting $\lambda$
and $c$.}
\label{tab:eurosat_lambda_selection}
\small
\setlength{\tabcolsep}{5pt}
\begin{tabular}{lccccccc}
\toprule
Model & Selected $\lambda$ & $c$ & $T$
& Accuracy $\uparrow$ & NLL $\downarrow$
& ECE $\downarrow$ & Brier $\downarrow$ \\
\midrule
ViT-B/16
& 0.0001 & 11.6998 & 0.0855
& 0.9602 & 0.1294 & 0.0066 & 0.0621 \\
Swin-V2-T
& 0.0001 & 11.4587 & 0.0873
& 0.9563 & 0.1355 & 0.0050 & 0.0656 \\
MobileNet-V2
& 10 & 10.6169 & 0.0942
& 0.9454 & 0.1803 & 0.0097 & 0.0847 \\
VGG-19
& 100 & 9.6856 & 0.1032
& 0.9289 & 0.2233 & 0.0100 & 0.1057 \\
\bottomrule
\end{tabular}
\end{table*}

Relative to leave-one-out scaling with fixed \(\lambda = 100\) in Table \ref{tab:eurosat_lambda_selection}, joint selection improves accuracy, NLL, and Brier score for ViT-B/16, Swin-V2-T, and MobileNet-V2, while leaving the VGG-19 results unchanged. MobileNet-V2 exhibits the largest accuracy gain, increasing from 0.9412 to 0.9454, accompanied by a reduction in NLL from 0.1864 to 0.1803. Overall, the EuroSAT results demonstrate the value of adapting the regularization strength to the dataset and backbone while estimating both hyperparameters using only the training data.

\begin{figure}[htbp]
    \centering
\includegraphics[width=\linewidth]{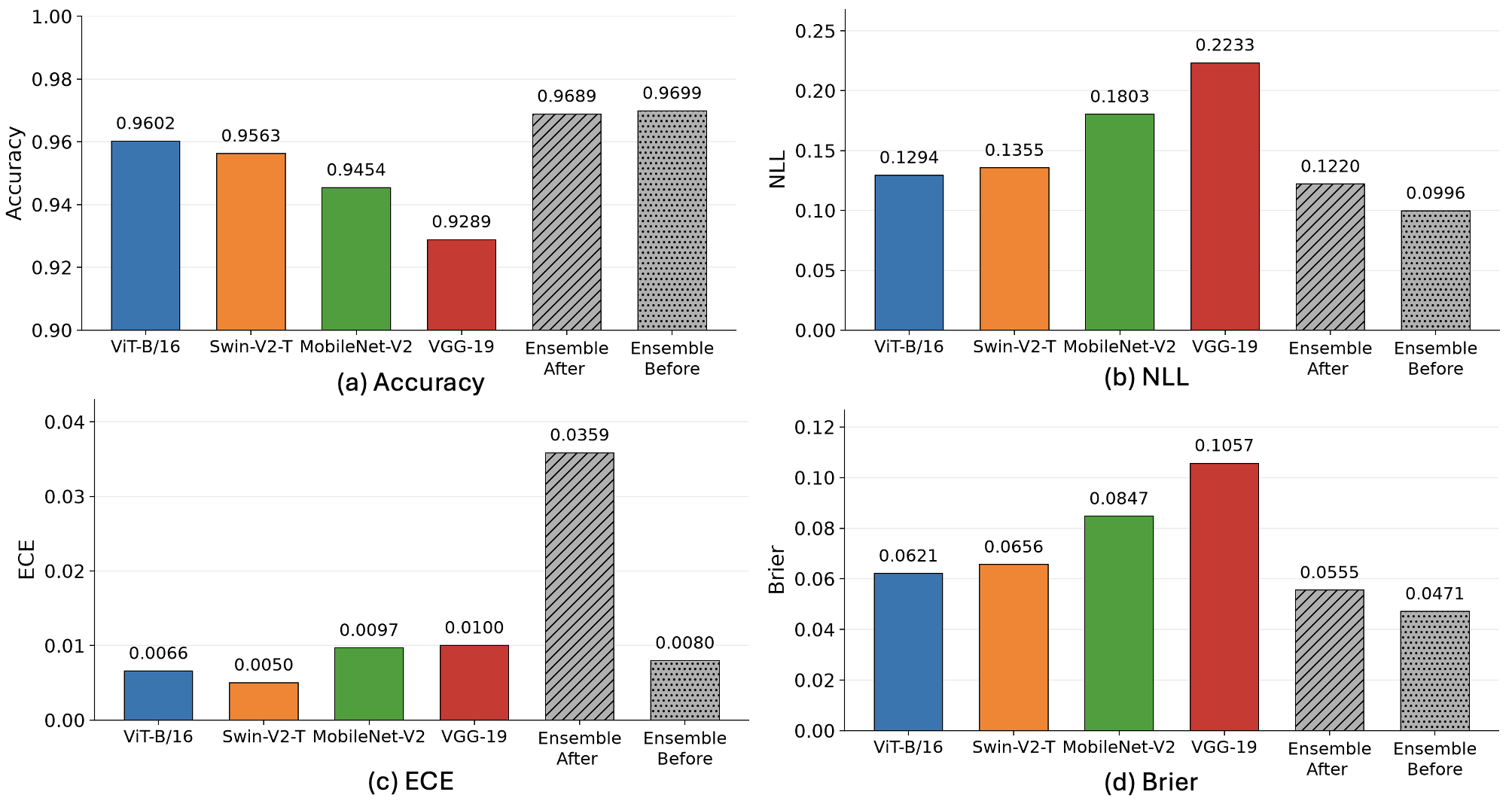}
    \caption{Performance of individual classifiers and ensembles on EuroSAT.}
\label{fig:eurosat_ensemble}
\end{figure}

Figure \ref{fig:eurosat_ensemble} evaluates whether combining the calibrated classifiers further improves performance on EuroSAT, using the same two averaging strategies considered for AIDERv2. Both ensembles outperform every individual backbone in accuracy, NLL, and Brier score, suggesting that the representations provide complementary predictive information. Averaging before softmax achieves the highest accuracy at 0.9699, compared with 0.9602 for the strongest individual classifier, ViT-B/16. It also reduces NLL from 0.1294 to 0.0996 and Brier score from 0.0621 to 0.0471. Averaging after softmax yields similar accuracy at 0.9689, but smaller improvements in NLL and Brier score. The calibration results reinforce the distinction between the two aggregation strategies observed on AIDERv2. Averaging after softmax produces an ECE of 0.0359, exceeding that of every individual classifier, whereas averaging before softmax maintains a substantially lower ECE of 0.0080. Across both datasets, these results favor averaging calibrated scores before softmax. 

\begin{figure}[htbp]
    \centering
\includegraphics[width=0.95\linewidth]{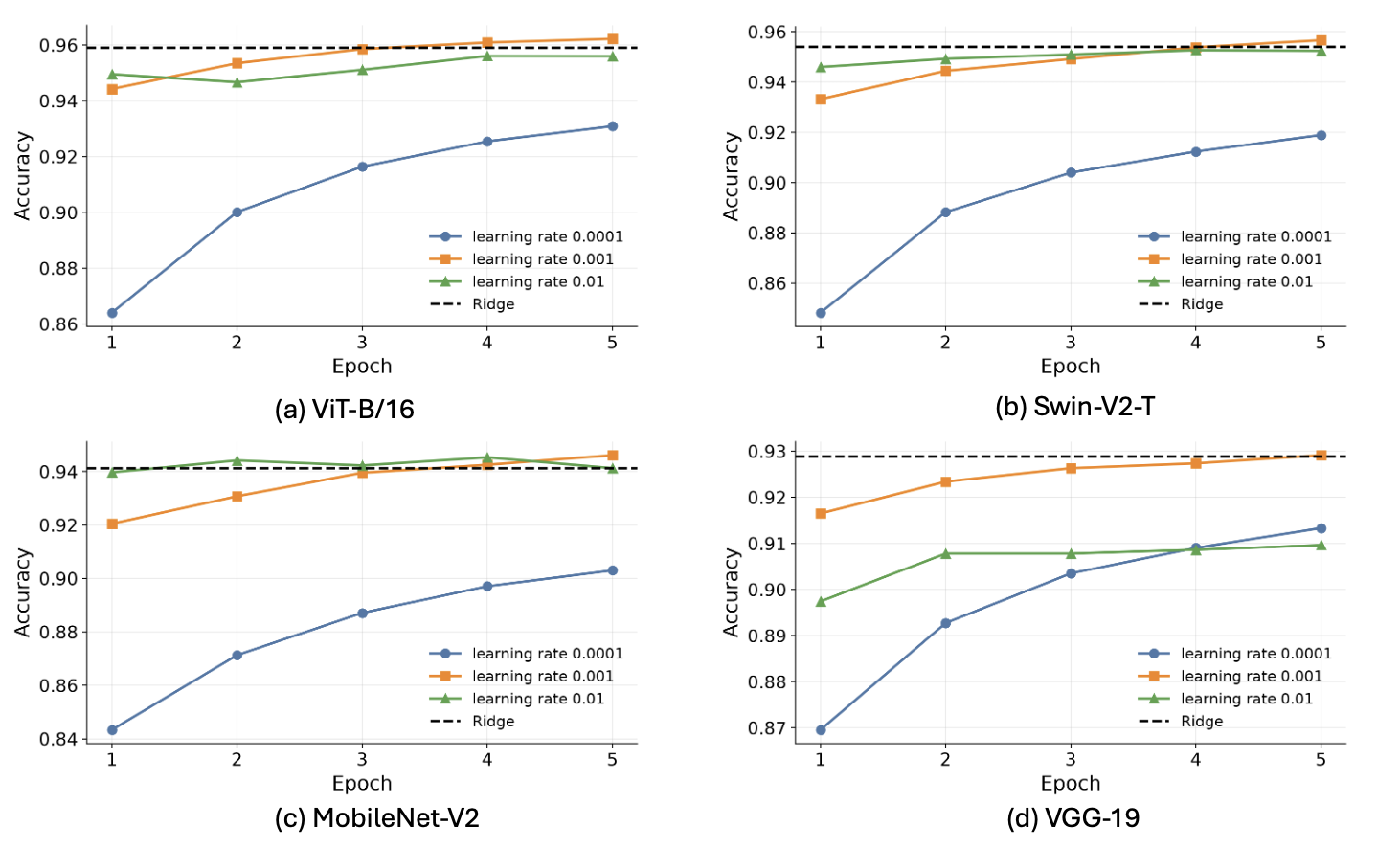}
    \caption{Accuracy of linear probing across learning rates and training epochs on EuroSAT.}
    \label{fig:eurosat_lp}
\end{figure}

Next, Figure \ref{fig:eurosat_lp} shows that analytic ridge classification remains competitive with gradient-based linear probing on EuroSAT. With a suitable learning rate and sufficient training epochs, linear probing can match or slightly exceed the ridge baselines. However, its performance varies with the optimization settings: a learning rate of \(10^{-4}\) yields slow convergence across all backbones, while increasing the learning rate to \(10^{-2}\) does not consistently improve accuracy and is particularly unfavorable for VGG-19. Ridge classification avoids these choices of learning rate and training duration, providing a unique solution for fixed features and a positive regularization parameter.

\begin{figure}[htbp]
    \centering
\includegraphics[width=0.7\linewidth]{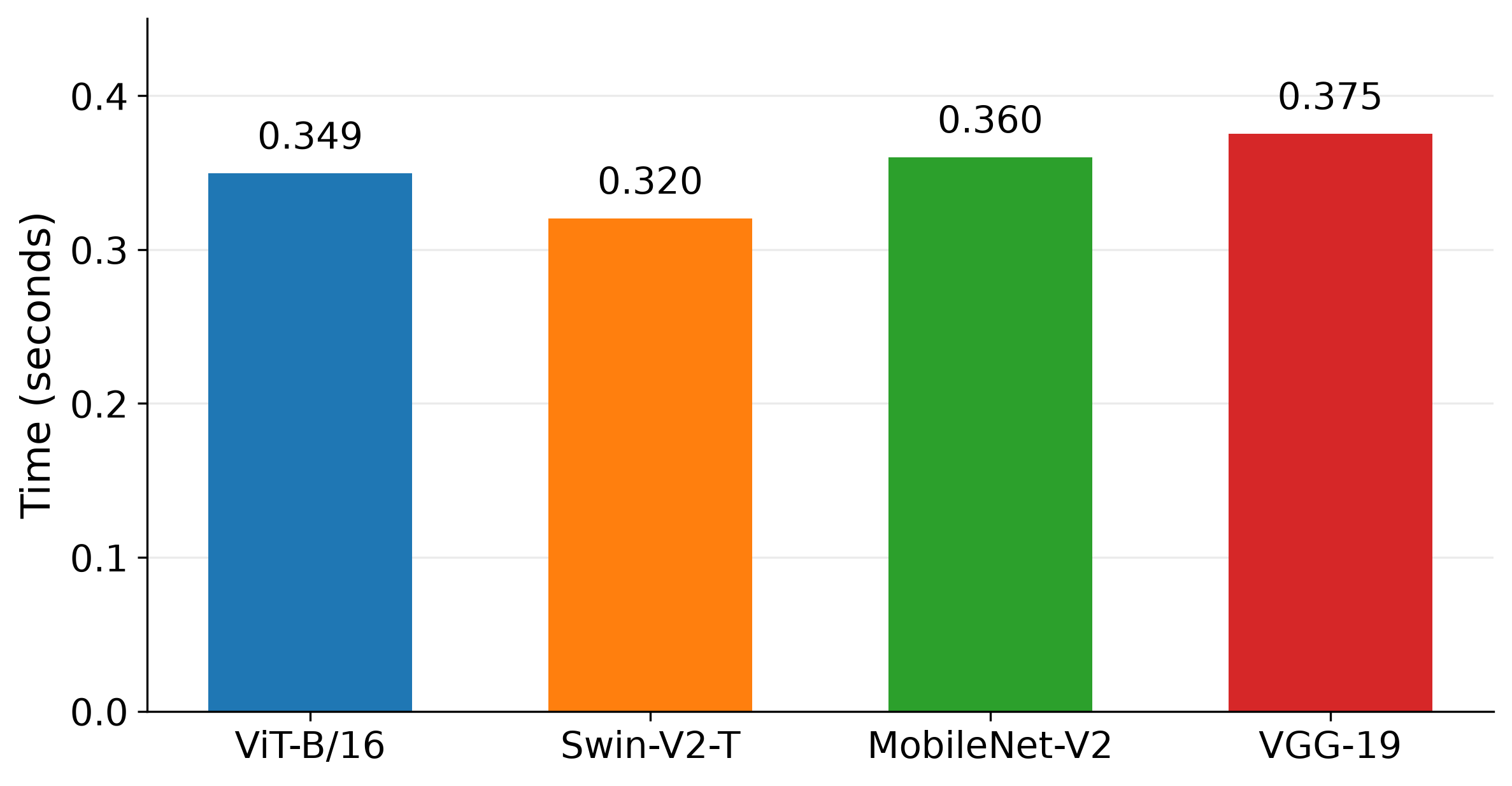}
    \caption{Per-epoch training time for linear probing on EuroSAT using cached features.}
\label{fig:eurosat_lp_time}
\end{figure}

Figure \ref{fig:eurosat_lp_time} reports per-epoch linear-probing times between 0.320 and 0.375 seconds using cached features. For the transformer-based backbones, one probing epoch therefore costs approximately as much as ridge fitting and leave-one-out calibration combined at a fixed regularization parameter. Additional epochs and learning-rate trials increase the probing cost, although ridge adaptation is not uniformly faster: for VGG-19, fitting and calibration take longer than the five probing epochs evaluated here. The practical benefit of analytic ridge adaptation is therefore its combination of competitive accuracy, direct fitting without iterative optimization, and calibration without a separate calibration set.

Among the evaluated backbones for both datasets, VGG-19 incurs the highest cost for ridge fitting and leave-one-out calibration because its feature dimension (\(d=4,\!096\)) is substantially larger than those of the other models. This cost could be reduced by constructing a low-rank approximation of the feature Gram matrix \(\mathbf{G}=\mathbf{X}^\top \mathbf{X}\), thereby accelerating the associated linear algebra operations \cite{drineas2005nystrom,pourkamali2019improved}. However, this approximation would alter the fitted classifier and the resulting leave-one-out scores, potentially degrading classification accuracy or calibration quality. We therefore retain exact computations in this study to evaluate the proposed framework without introducing additional approximation error.


\section{Conclusion}\label{sec:conc}

This work developed an analytic framework for adapting and calibrating pretrained vision models without requiring a separate calibration set. Using frozen backbone features, the framework fits a ridge classifier through regularized least squares and exploits its analytic structure to recover exact leave-one-out class scores from a single fit. These scores provide an out-of-sample basis for selecting a calibration scale while retaining all available training examples for classifier fitting. The connection between target scaling and temperature scaling further clarifies how a single positive parameter adjusts predictive confidence without changing the predicted labels of a fixed classifier. By extending the leave-one-out criterion to jointly select the regularization strength and calibration scale, the framework provides a data-driven procedure for both adaptation and calibration using only the training data.

Experiments on AIDERv2 and EuroSAT demonstrate that accurate ridge predictions can nevertheless exhibit substantial underconfidence when their scores are passed directly through softmax. Across convolutional and transformer-based backbones, the proposed calibration procedure substantially improves negative log-likelihood, expected calibration error, and Brier score, with performance generally comparable to temperature scaling on a separate held-out set. Comparisons with in-sample scaling also demonstrate the value of removing each training example’s influence on its own prediction, particularly for VGG-19. Furthermore, combining the calibrated classifiers improves accuracy and overall probabilistic performance on both datasets, although the ensemble results show that calibration is not automatically preserved under aggregation. These findings support evaluating the quality of predictive probabilities alongside classification accuracy when adapting pretrained models.

The computational results highlight the practical appeal of this approach for resource-constrained environments. Once features are extracted and cached, classifier fitting and leave-one-out calibration require only standard linear algebra operations and a one-dimensional optimization, without repeated backbone evaluations or gradient-based classifier training. Ridge adaptation achieves competitive accuracy while avoiding sensitivity to learning rates, initialization, and training duration; its regularization and calibration parameters can instead be selected through leave-one-out NLL. MobileNet-V2 offers a particularly favorable balance between feature-extraction cost and predictive utility. On the hardware used in our experiments, extracting features across all splits takes less than 50 seconds for either dataset, while ridge fitting and calibration remain inexpensive; on EuroSAT, these subsequent steps require only 0.53 seconds at a fixed regularization parameter. Thus, useful pretrained representations and reliable predictive probabilities can be obtained without relying exclusively on larger, more computationally demanding backbones.

Several directions could further improve the efficiency and scope of the framework. Because feature extraction accounts for most of the measured runtime, future work could investigate backbone quantization, pruning, and knowledge distillation, together with more efficient data-loading and preprocessing pipelines. A central question is how much this upfront cost can be reduced while preserving both classification accuracy and the effectiveness of leave-one-out calibration. A second direction is to extend the framework to streaming data and changing deployment conditions, where classifier weights and calibration parameters must be updated as new labeled examples become available. 

\bibliographystyle{siamplain}
\bibliography{example_references}

\end{document}